\documentclass[letterpaper]{article} 
\usepackage{aaai2027}  
\usepackage[hyphens]{url}  
\usepackage{graphicx} 
\usepackage{natbib}  
\usepackage{caption} 
\usepackage{algorithm}
\usepackage{algorithmic}

\usepackage{newfloat}
\usepackage{listings}
\usepackage{array}
\usepackage{amsfonts}
\usepackage{amsmath}
\usepackage{amssymb}
\DeclareCaptionStyle{ruled}{labelfont=normalfont,labelsep=colon,strut=off} 
\floatstyle{ruled}
\newfloat{listing}{tb}{lst}{}
\floatname{listing}{Listing}

\usepackage{booktabs}
\title{DYNAMITE: An Audio-Driven Talking Head Dataset with Natural Head Pose and Gaze}
\author{
    Xiangwei Shi,
    Jan van Gemert
}
\affiliations{

    Computer Vision Lab, Delft University of Technology, the Netherlands \\
    \{x.shi-3, j.c.vangemert\}@tudelft.nl
}

\begin{document}
\copyrighttext{Licensed under CC BY 4.0, except for
images depicting identifiable human participants,
which are excluded from this licence.}
\maketitle
\begin{abstract}
Audio-driven talking head generation has achieved strong lip synchronization and visual fidelity, yet generated faces often lack the spontaneous head pose and gaze behavior observed in natural conversation. While recent studio datasets offer rich geometric supervision, they commonly rely on script-reading protocols that artificially constrain head motion and fixate gaze on screens. We introduce the Dynamic Talking Head (DYNAMITE) dataset, a calibrated multi-view dataset recorded during unscripted face-to-face conversations, providing synchronized high-resolution video and audio together with 3D facial landmarks, head pose, and gaze direction annotations, capturing broader head pose and gaze distributions than scripted datasets. We establish an initial person specific benchmark using representative 2D and 3D Gaussian Splatting (3DGS) paradigms, demonstrating the utility of our multi-modal supervision annotations. Furthermore, because head pose generation is inherently one-to-many, conventional Landmark Distance severely penalizes plausible head movements by forcing a deterministic match to a single ground-truth pose. We therefore introduce Pose-Invariant Landmark Distance (PI-LMD), which isolates non-rigid facial deformation by factoring out global rigid alignment. Controlled experiments demonstrate its pose invariance and sensitivity to non-rigid deformation.
\end{abstract}
\section{Introduction}
Audio-driven talking head generation is a key technology for telepresence, digital media, and human-computer interaction. Given a speech audio clip and a reference identity, the goal is to synthesize a realistic, temporally synchronized talking head video. While recent methods have made significant progress in lip synchronization and visual fidelity~\cite{jamaludin2019you,suwajanakorn2017synthesizing,li2024talkinggaussian,cudeiro2019capture,lahiri2021lipsync3d,wang2023lipformer}, true perceptual realism depends on more than mouth movements but also modeling non-verbal behaviors. In typical use cases, such as a digital presenter, naturalness is heavily influenced by head pose, blinks,
and shifts in gaze direction. These subtle behaviors convey engagement and contribute to more natural-looking talking heads, helping to reduce the ``uncanny valley'' effect.
\begin{figure}[h]
    \centering
    \includegraphics[width=0.83\columnwidth]
        {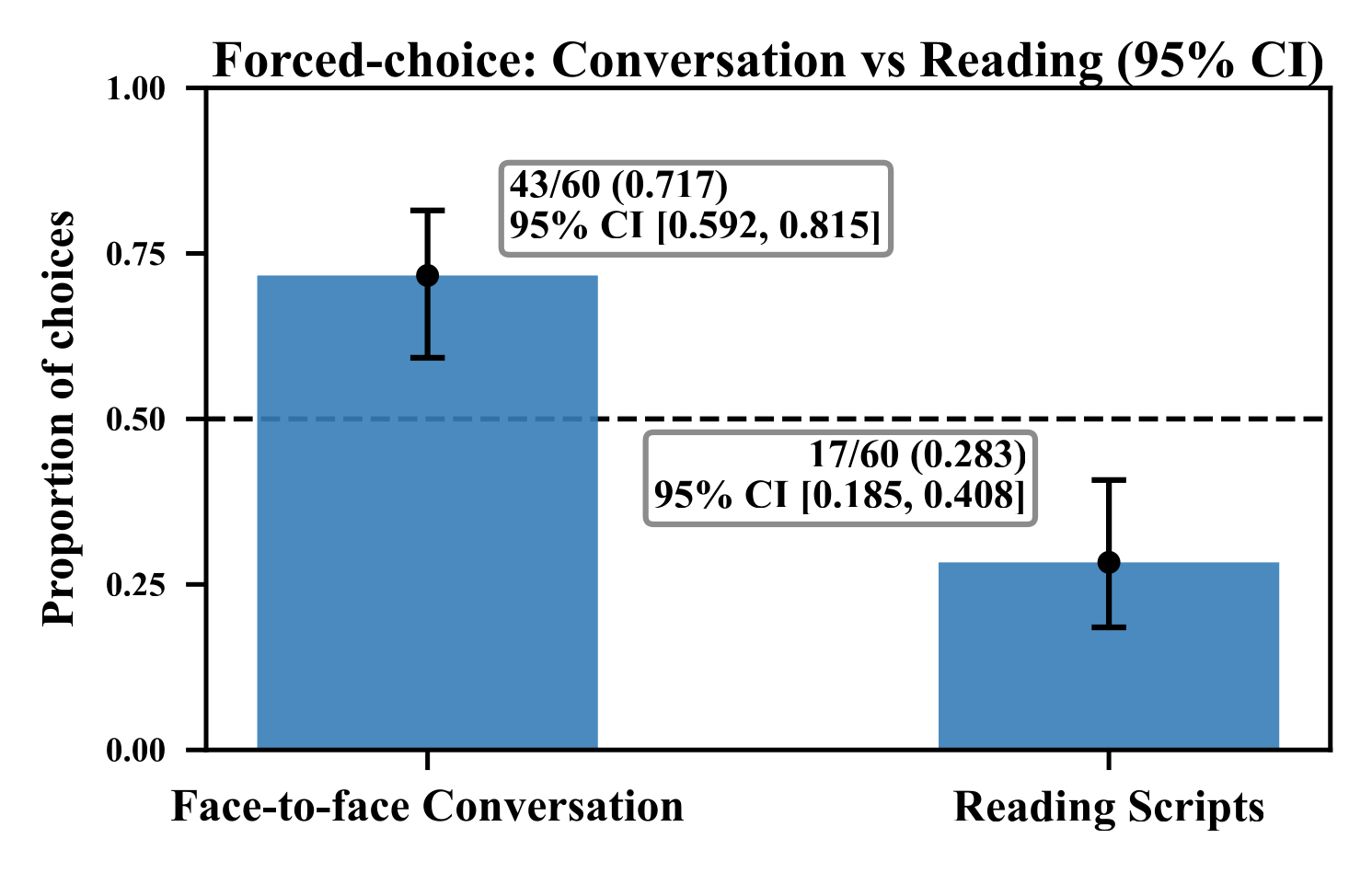}
    \caption{Human preference between face-to-face conversation and script reading. Across two matched speaker pairs, 30 raters provided 60 forced-choice responses, of which \textbf{71.7\%} favored the face-to-face conversation condition.}
    \label{fig:intro}
\end{figure}
\begin{figure*}[t]
    \centering
    \includegraphics[width=0.9\textwidth]{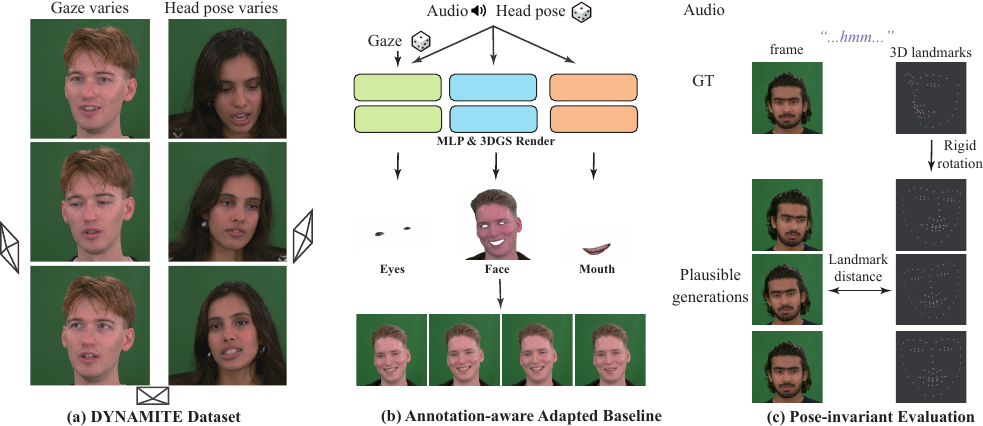}
    \caption{Overview of DYNAMITE.
    (a) DYNAMITE captures unscripted face-to-face conversations and provides single-speaker video and audio with a wide range of natural head poses and gaze directions; examples illustrate gaze variations and head pose variations.
    (b) The annotation-aware adapted baseline exploits these annotations for deterministic reconstruction and stochastic motion generation.
    (c) PI-LMD removes rigid head pose discrepancy before measuring residual facial landmark error. Identifiable human images are excluded from the CC BY 4.0 licence.}
    \label{fig:overview}
\end{figure*}
Existing talking head datasets present a trade-off between natural behavior and rich geometric supervision. Earlier large scale in-the-wild datasets contain natural speech behavior, but are restricted to uncalibrated single-view streams, providing limited supervision beyond audio and video. In contrast, recent studio datasets provide synchronized multi-view recordings, camera calibration, and 3D facial information, but commonly rely on script-reading protocols where participants read from a screen, resulting in constrained head poses and screen-directed fixated gaze. This raises an important question: \textit{Do viewers prefer conversational head and gaze behavior over reading-style behavior?} To investigate this, we conducted a separate human preference study using matched videos of real speakers recorded under two conditions: an unscripted face-to-face conversation and reading scripts from a screen. As shown in Fig.~\ref{fig:intro}, viewers significantly preferred the conversation condition over script reading condition, with eye movement most frequently cited as the reason. Although the study uses real rather than generated videos, it directly compares conversational and reading-style behaviors, supporting our motivation to collect talking head data under natural face-to-face conditions. Motivated by our human study result, we introduce the ``\textbf{Dynamic Talking Head}''~\textbf{(DYNAMITE)} dataset, combining unscripted face-to-face behavior with calibrated, synchronized multi-view capture. We record conversations between a participant and a facilitator and extract single-speaker video and audio segments that preserve spontaneous head motion, gaze shifts, and blinks. DYNAMITE provides 3D facial landmarks, head pose, and gaze direction annotations with camera calibration, and exhibits broader distributions of head pose and gaze than scripted datasets. While natural gaze behavior inherently involves complex dynamics like fixations, saccades, and micro-movements, we focus on continuous 3D gaze direction vectors as a directly measurable and highly effective indicator of behavioral diversity, leaving fine-grained temporal tracking to future expansions. Further details of the human study and statistical analyses are provided in the appendix.

To establish an initial benchmark on DYNAMITE, we evaluate a 3DGS-based method, \textit{TalkingGaussian}~\cite{li2024talkinggaussian}, and a VAE-based method, \textit{EDTalk}~\cite{tan2024edtalk}, using their original formulations on our dataset. Since the evaluated baselines do not natively exploit all of these annotations, we additionally adapt a multi-branch 3DGS baseline that incorporates head pose, gaze, blink, and facial motion supervision in DYNAMITE. Our benchmark analysis and accompanying annotation ablation studies do not seek to propose a novel model architecture; instead, they demonstrate how the richer annotations in DYNAMITE can guide future talking head generation.

Existing evaluation metrics for talking head generation mainly assess image quality, identity preservation, and lip synchronization, and remain useful for these purposes. However, the widely adopted Landmark Distance (LMD)~\cite{chen2018lip,chen2019hierarchical} directly compares generated facial landmarks against a single ground-truth target, effectively enforcing an arbitrary one-to-one mapping. In contrast, talking head generation is inherently stochastic one-to-many: an identical speech audio can naturally yield multiple plausible head poses. LMD heavily penalizes a plausible generated pose simply because its global head pose differs from the recorded one, thereby conflating rigid head pose changes with local, non-rigid facial expression errors. To address this limitation, we introduce \textbf{Pose-Invariant Landmark Distance (PI-LMD)}, which isolates non-rigid facial deformation by factoring out global rigid alignment. We rigorously validate this decoupled sensitivity through controlled rigid pose rotation and non-rigid perturbation experiments, demonstrating its pose invariance and sensitivity to non-rigid deformation.

To summarize, our contributions are twofold: (i) We introduce the ``Dynamic Talking Head''~(DYNAMITE) dataset for audio-driven talking-head generation, a calibrated multi-view, high-resolution dataset captured during unscripted face-to-face conversations, together with 3D facial landmarks, head pose, and gaze direction annotations. We further establish an initial person specific benchmark that exploits these richer annotations; (ii) We propose Pose-Invariant Landmark Distance (PI-LMD), which isolates non-rigid facial deformation by factoring out global rigid alignment.


\begin{table*}[t]
\centering
\small
{
\setlength{\tabcolsep}{3pt}
\begin{tabular}{
    >{\raggedright\arraybackslash}p{1.75cm}
    >{\centering\arraybackslash}p{0.65cm}
    >{\centering\arraybackslash}p{0.55cm}
    >{\centering\arraybackslash}p{1.60cm}
    >{\centering\arraybackslash}p{1.40cm}
    >{\raggedright\arraybackslash}p{4.88cm}
    >{\raggedright\arraybackslash}p{5.85cm}
}
\toprule
Dataset
& \#Sub.
& \#Cam.
& Resolution
& Duration
& Protocol
& Annotations \\
\midrule

LRW
& $>$1000
& 1
& $112{\times}112$
& --
& Isolated words from television
& -- \\

VoxCeleb2
& 6112
& 1
& --
& --
& Unscripted interviews
& -- \\

MEAD
& 60
& 7
& $1920{\times}1080$
& $\sim$38 min
& Scripted sentence reading
& Emotion \\

HDTF
& $>$300
& 1
& 720p--1080p
& $\sim$3 min
& In-the-wild, camera-facing speech
& -- \\

NeRSemble
& 222
& 16
& $3208{\times}2200$
& $\sim$1 min
& Scripted sentence reading
& Camera calibration \\

EmoTalk3D
& 30
& 11
& $512{\times}512$
& $\sim$20 min
& Scripted sentence reading
& Calibration, 3D mesh, emotion \\

GaussianSpeech
& 6
& 16
& $3208{\times}2200$
& 30--35 min
& Scripted sentence reading
& Camera calibration \\

TKED & 669 & 1 & Mixed & $\sim$1.3 min
& In-the-wild, existing videos
& FLAME (face, head, gaze) \\

\midrule

\textbf{DYNAMITE}
& \textbf{30}
& \textbf{12}
& \textbf{$4096\times3008$}
& \textbf{27--39 min}
& \textbf{Unscripted face-to-face conversation}
& \textbf{Calibration, 3D landmarks, head pose, gaze} \\

\bottomrule
\end{tabular}
}
\caption{Comparison of audio-driven talking-head datasets. To our knowledge, DYNAMITE is the only dataset combining unscripted face-to-face conversation, synchronized multi-view 4K capture, and per-frame head pose and gaze annotations. Duration denotes the approximate per-subject recording time.
\#Sub. and \#Cam. denote the numbers of subjects and cameras.}
\label{tab:dataset_comparison}
\end{table*}

\section{Related Work}
\paragraph{Audio-Driven Talking-Head Generation.} Most audio-driven talking head methods prioritize lip synchronization and visual fidelity, while head pose is fixed~\cite{jamaludin2019you,suwajanakorn2017synthesizing,cudeiro2019capture,lahiri2021lipsync3d,wang2023lipformer}, transferred from a driving source, or externally controlled~\cite{zhou2021pose,liang2022expressive}. Later methods generate head motion directly from audio. SadTalker~\cite{zhang2023sadtalker} predicts diverse pose sequences using a VAE model, EDTalk~\cite{tan2024edtalk} models head pose with normalizing flows, and diffusion-based approaches~\cite{yu2023talking,xu2024vasa} generate stochastic facial and head motion implicitly. Concurrent with our work, TalkingEyes~\cite{zhuang2026talkingeyes} jointly models head pose and gaze trajectories from speech.


\paragraph{Talking Head Datasets.} Prior talking-head datasets generally present a trade-off between natural behavioral dynamics and dense geometric supervision. Large-scale in-the-wild and broadcast datasets, such as LRW~\cite{chung2016lip}, LRS2~\cite{Chung17,Chung18b}, VoxCeleb~\cite{Chung18b,Nagrani17,Nagrani19}, CelebV-HQ~\cite{zhu2022celebvhq}, and HDTF~\cite{zhang2021flow}, contain thousands of unique identities and unscripted behavioral distributions. However, these internet-crawled videos are limited to low-resolution, uncalibrated single-view streams with significant lighting and compression noise, offering no explicit 3D geometric supervision beyond raw pixels.  Recent studio datasets, such as MEAD~\cite{wang2020mead}, NeRSemble~\cite{kirschstein2023nersemble}, EmoTalk3D~\cite{he2024emotalk3d}, and GaussianSpeech~\cite{aneja2025gaussianspeech}, provide multi-view recordings, camera calibration, and, in some cases, 3D facial information. However, they typically require participants to read predefined scripts from a screen or teleprompter. While this simplifies audio-to-lip alignment, it introduces a severe screen-reading bias that artificially constrains head movement and forces a fixed gaze direction toward the monitor. Concurrent with our work, TalkingEyes~\cite{zhuang2026talkingeyes} introduces TKED, whose pseudo ground truth head pose, facial motion, and gaze annotations are estimated from existing monocular videos in VoxCeleb2 and HDTF. DYNAMITE instead combines unscripted face-to-face conversation using a synchronized and calibrated multi-view capture system, providing natural head pose and gaze behavior together with rich 3D supervision.

\paragraph{Talking Head Evaluation.} Existing evaluation metrics for talking head generation assess complementary aspects of the output. PSNR, SSIM~\cite{wang2004image}, LPIPS~\cite{zhang2018unreasonable}, and FID~\cite{heusel2017gans} measure image quality, while identity similarity metrics evaluate identity preservation.
SyncNet~\cite{chung2016lip} measures audio--lip synchronization, and these metrics remain suitable for their respective purposes. Recently, THEval~\cite{quignon2026theval} introduced a comprehensive evaluation framework covering visual quality, naturalness, and synchronization. Landmark Distance (LMD)~\cite{chen2018lip,chen2019hierarchical} is commonly used to evaluate facial and head movements by directly comparing the generated facial landmarks with those of the corresponding ground truth frame. However, this comparison requires the generated head pose to match the single recorded pose. For head pose generation, this imposes a one-to-one correspondence on an inherently one-to-many task and heavily penalizes plausible pose variations. Our PI-LMD addresses this limitation by isolating non-rigid facial deformation by factoring out global rigid alignment, enabling the objective evaluation of one-to-many talking head generation.

\begin{figure*}[t]
    \centering
    \includegraphics[width=0.82\textwidth]{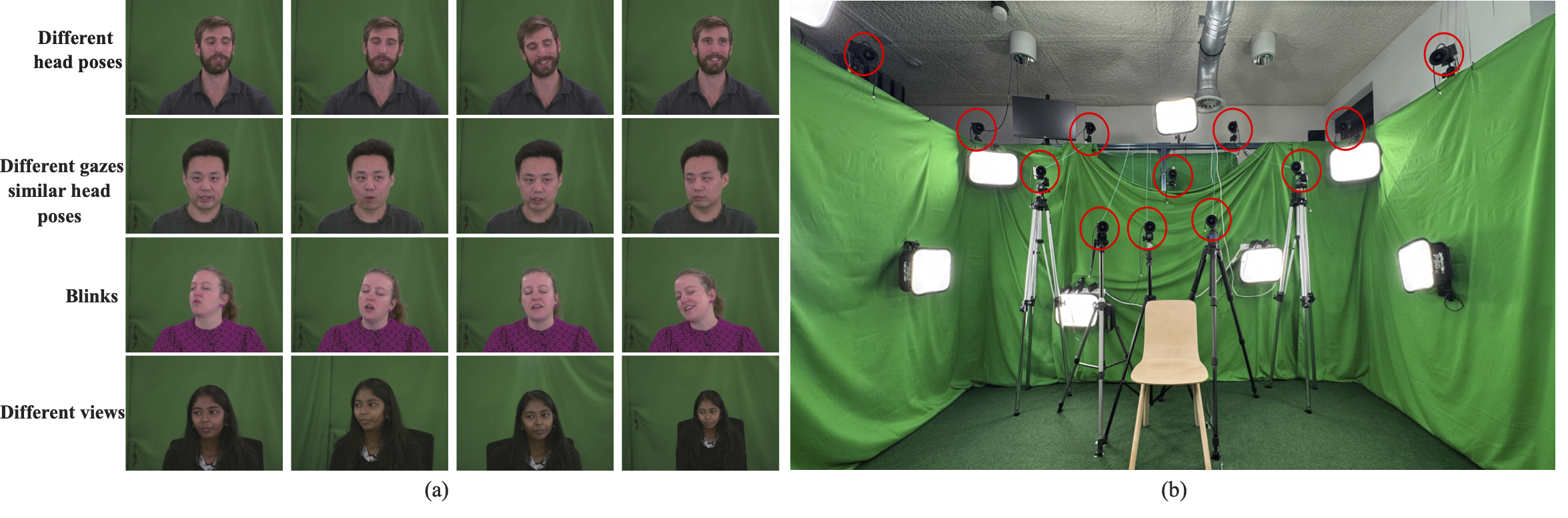}
    \caption{Overview of DYNAMITE. (a) Representative frames illustrating variations in head pose, different gaze directions under similar head poses, blinking, and synchronized multi-view observations. (b) The capture setup, comprising 12 synchronized cameras positioned around the participant. The participant's view toward the facilitator is also shown. Identifiable human images are excluded from the CC BY 4.0 licence.}
    \label{fig:dataset}
\end{figure*}

\section{DYNAMITE Dataset}

We introduce DYNAMITE, a calibrated multi-view dataset for audio-driven talking head generation. 
Table~\ref{tab:dataset_comparison} compares DYNAMITE with existing talking head datasets. The data collection received institutional ethics approval, and all participants provided informed consent for recording, processing, and research release. The designated repository for DYNAMITE is 4TU.ResearchData, with controlled access in accordance with the General Data Protection Regulation.

\paragraph{Capture Setup and Conversation Protocol.} Our capture system consists of 12 hardware-synchronized machine-vision cameras, as shown in Fig.~\ref{fig:dataset}. Ten cameras observe the participant from approximately frontal viewpoints, while two additional cameras capture side profiles. The cameras are mounted at three different heights to support robust multi-view reconstruction. Audio is recorded using wearable microphones and synchronized with the cameras through timecode, with an audio--video alignment error below $1/60 s$. Details of the capture system are provided by~\citet{shi2026synchronized}.

To elicit natural head and gaze behavior, each participant engages in an unscripted face-to-face conversation with a facilitator seated opposite them. Questions are not provided in advance, so responses are spontaneous rather than reading from a teleprompter. To preserve natural face-to-face behavior, we intentionally avoid wearable eye-tracking devices. This protocol allows participants to naturally shift gazes, blink, and move heads while speaking. 


\paragraph{Preprocessing and Annotations.} We apply speaker diarization~\cite{Plaquet23,Bredin23} to remove the facilitator's speech and isolate the participant's speaking segments. Silent intervals are removed to produce individual clips for audio-driven talking head generation. Phonetic and prosodic audio features are extracted from each clip. 

For every camera view, OpenFace~\cite{Baltrusaitis2018OpenFace2} estimates per-frame 2D facial landmarks and gaze directions nonintrusively. Using the calibrated camera parameters, we employ EasyMocap~\cite{shuai2022multinb} to triangulate the multi-view 2D detections into 3D facial landmarks. Head pose is represented as a rigid transformation relative to the coordinate system of the main camera. To improve the robustness of gaze annotations, estimates from valid camera views are transformed into a common 3D coordinate system and aggregated across views. The resulting gaze vector is expressed in the head coordinate system, separating eye orientation from rigid head rotation.
Together, the released annotations comprise 3D facial landmarks, head pose, gaze direction, and blinking information. 

\begin{figure*}[h]
    \centering
    \includegraphics[width=0.29\textwidth]
        {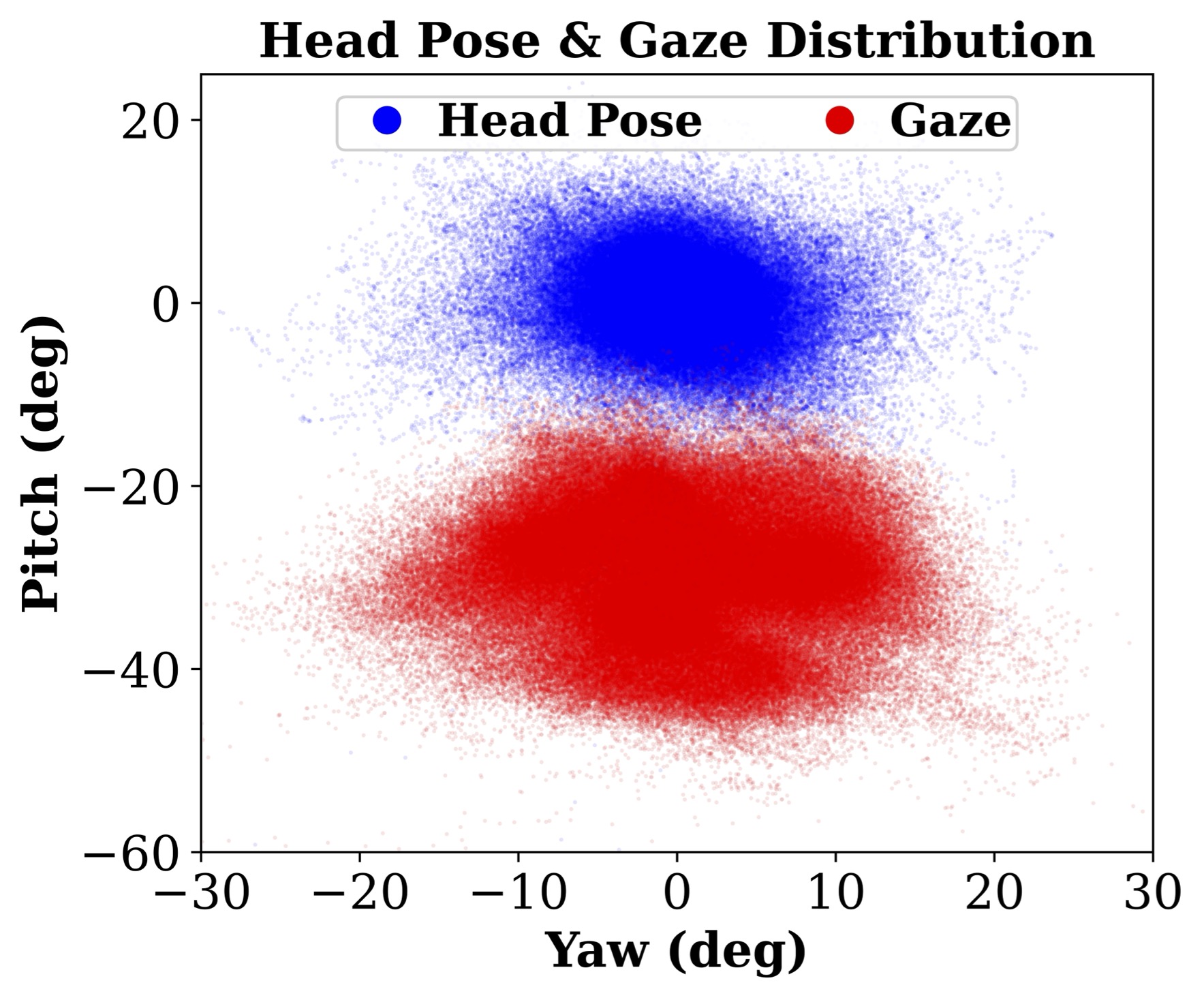}
    \hfill
    \includegraphics[width=0.29\textwidth]
        {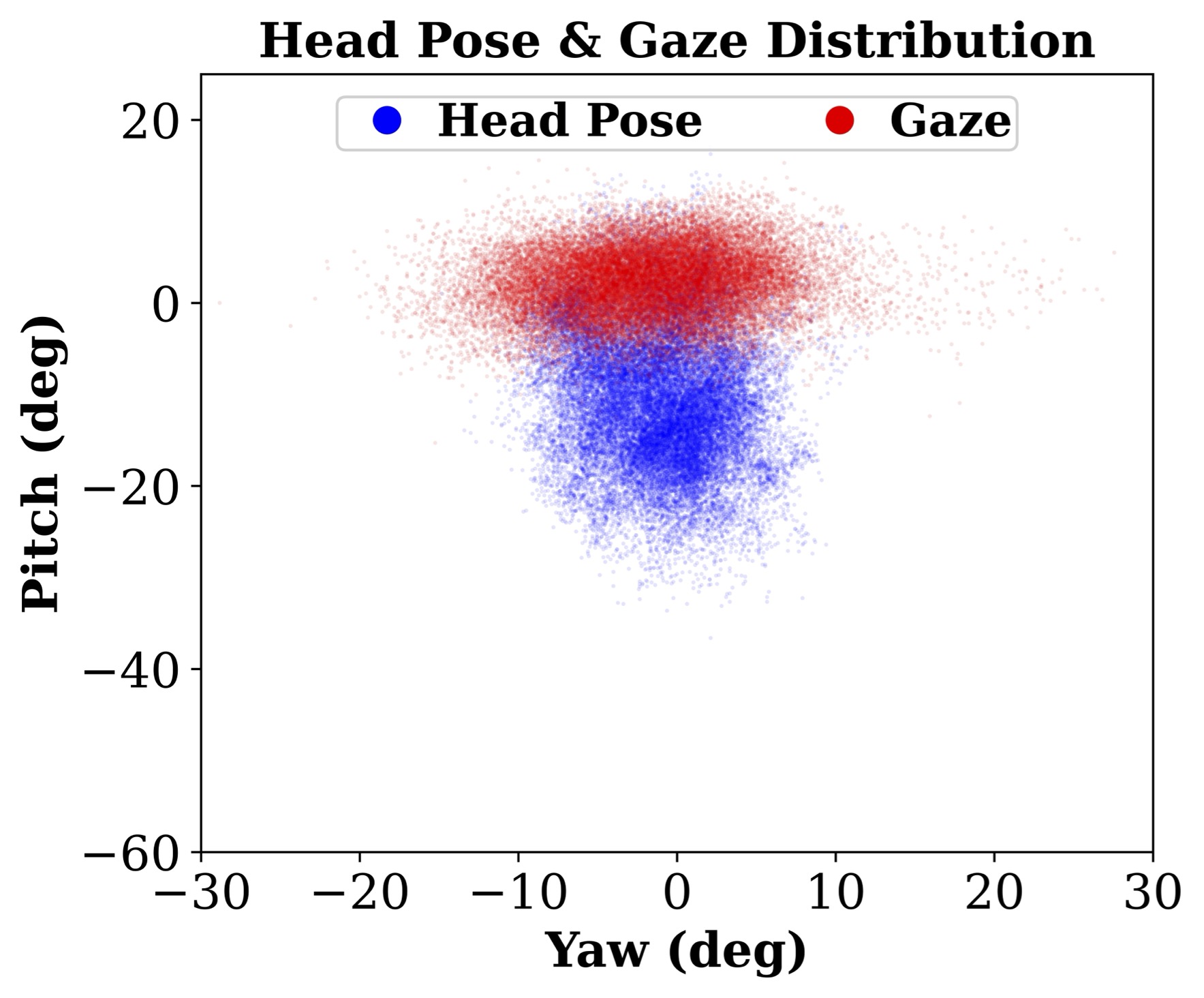}
    \hfill
    \includegraphics[width=0.29\textwidth]
        {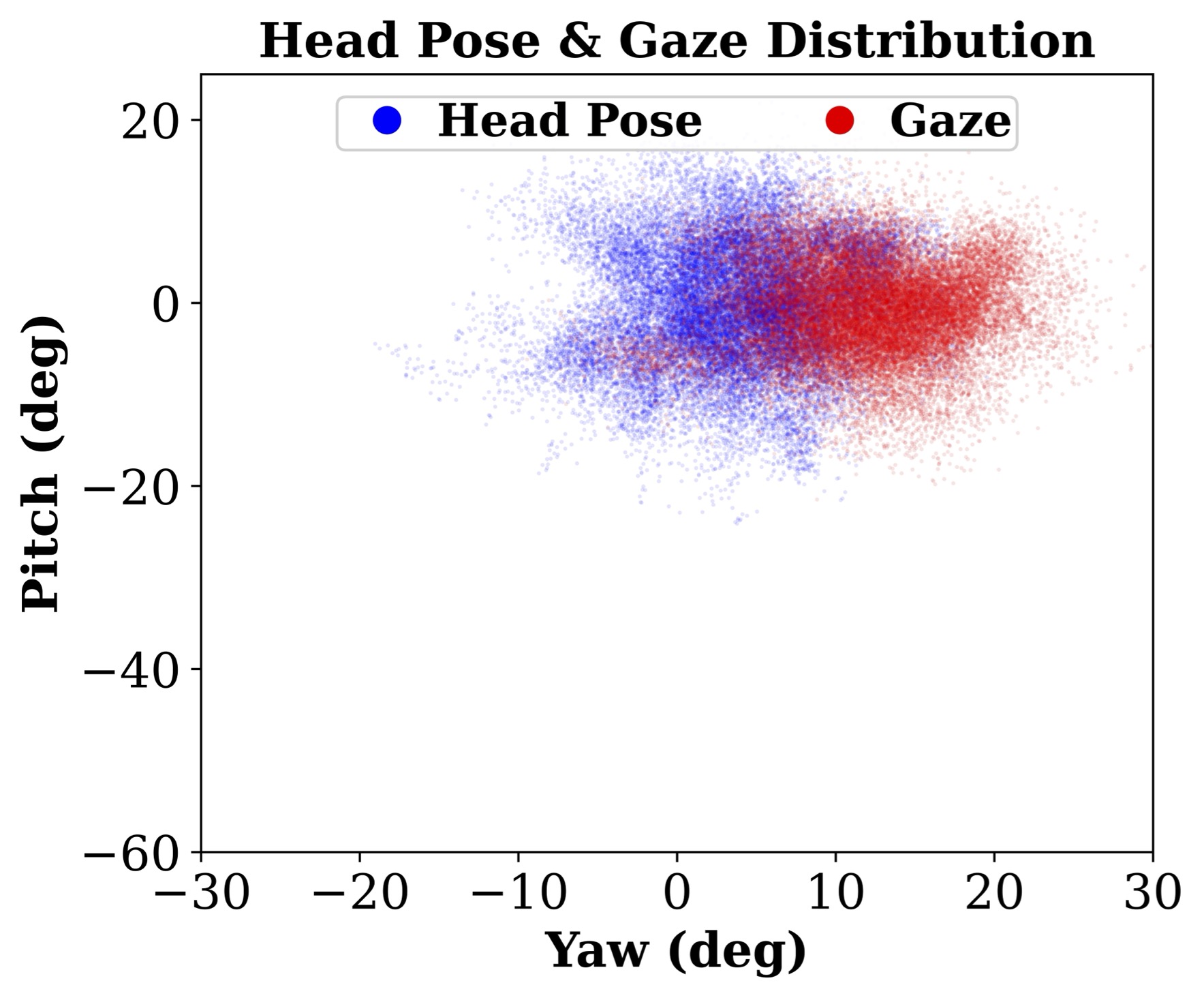}

    \par
    \makebox[0.3\textwidth]{(a) DYNAMITE}
    \hfill
    \makebox[0.3\textwidth]{(b) MEAD}
    \hfill
    \makebox[0.3\textwidth]{(c) EmoTalk3D}
    \caption{Head pose and gaze yaw--pitch distributions across datasets. DYNAMITE exhibits broader variations than scripted datasets, MEAD and EmoTalk3D, whose distributions are concentrated around near-frontal head poses and narrower gaze regions. Head pose is represented relative to the camera, while gaze is represented relative to the head.}
    \label{fig:dataset_gaze_pose_dist}
\end{figure*}

\paragraph{Dataset Statistics and Comparison.} DYNAMITE contains approximately 16.5 hours $\times$ 12 views of synchronized multi-view video from 30 participants, including 18 male and 12 female participants, recorded at 4K resolution of $4096 \times 3008$ and 30fps. Each participant contributes 27--39 minutes of footage, divided into approximately 47 clips after removing facilitator speech and silent intervals. Participants were primarily bachelor's, master's, and PhD students. Recruitment considered demographic diversity, although exact age and ethnicity were not collected under the approved ethics protocol.

Figure~\ref{fig:dataset_gaze_pose_dist} compares yaw--pitch distributions of head pose and gaze in DYNAMITE, MEAD~\cite{wang2020mead}, and EmoTalk3D~\cite{he2024emotalk3d}. The two screen-directed datasets are concentrated around near-frontal head poses and narrow gaze regions, whereas DYNAMITE exhibits substantially broader variation in both signals. Head pose is represented relative to the camera, while gaze is represented in the head coordinate system; therefore, the observed gaze variation reflects eye orientation rather than rigid head rotation. Additional details of the capture system, annotation pipeline, and dataset statistics are provided in the appendix.


\section{Benchmark Setting and Models}

We establish an initial benchmark for person specific audio-driven talking head generation on DYNAMITE. Following the protocol commonly used in prior talking head studies, including MEAD~\cite{wang2020mead}, EmoTalk3D~\cite{he2024emotalk3d}, and GaussianSpeech~\cite{aneja2025gaussianspeech}, a separate model is trained for each participant and evaluated on held-out speech segments from the same identity.


\subsection{Benchmark Methods}

We evaluate EDTalk~\cite{tan2024edtalk}, a VAE based 2D method, and TalkingGaussian~\cite{li2024talkinggaussian}, a 3DGS based method, using their original formulations on DYNAMITE. To examine how the additional annotations can support generation, we also adapt TalkingGaussian to incorporate head pose, gaze, blink, and facial motion supervision. The adapted baseline is described below.

\noindent\textbf{Annotation-aware 3DGS Baseline.} To exploit motion annotations in DYNAMITE, we adapt TalkingGaussian. TalkingGaussian decomposes the talking head into a mouth branch and a remaining face branch. Following the facial decomposition of TalkingGaussian and the explicit eye modeling of GazeNeRF~\cite{ruzzi2023gazenerf}, we introduce a dedicated eye branch, resulting in separate branches for the eyes, mouth, and remaining face. The eye branch incorporates gaze and blink signals, the mouth branch models speech related facial motion, and the remaining face branch captures motion outside the eye and mouth regions. The outputs of three branches are combined to render the final frame. As shown in Fig.~\ref{fig:overview}(b), the adapted baseline uses DYNAMITE's annotations to drive separate eye, mouth, and remaining face branches.

During training, the temporal modules are supervised using the annotated head pose, gaze direction, and blink signals, while the renderer is driven by these annotations together with audio and facial motion features. To generate these conditions at inference, we employ autoregressive normalizing flows for head pose and gaze and a recurrent network for blinking. Head pose and blink are first generated from audio, after which gaze is generated from audio conditioned on the generated head pose and blink signals. The resulting head pose, gaze, and blink sequences then drive the three branch renderer. This formulation allows the baseline to generate stochastic motion while using the richer behavioral supervision provided by DYNAMITE. The model architecture, training procedure, and head pose and gaze representations are detailed in the appendix.

\section{Pose-Invariant Landmark Distance}

The standard Landmark Distance (LMD) directly compares the 2D facial landmarks detected in a generated frame with those in the corresponding ground-truth frame. This comparison assumes that the generated head pose should match the single recorded pose. However, audio-driven talking-head generation is inherently one-to-many: the same speech can correspond to multiple plausible head pose trajectories. To evaluate non-deterministic, one-to-many talking head generation without penalizing valid stochastic head trajectories, we introduce Pose-Invariant Landmark Distance (PI-LMD). Directly comparing raw landmark coordinates conflates global head pose differences with nonrigid facial deformation. PI-LMD instead isolates the non-rigid facial changes by factoring out the rigid head pose discrepancy before measuring the residual landmark error. Unlike P-MPJPE~\cite{martinez2017simple,kanazawa2018end} in 3D human pose estimation, which employs 3D-to-3D Procrustes alignment, PI-LMD employs 3D-to-2D PnP alignment to evaluate facial landmark fidelity in the image space.

Given the reference 3D landmarks at frame t, $X_t\in\mathbb{R}^{3\times n}$, the 2D landmarks detected in the generated frame, $d_t^{\text{gen}}\in \mathbb{R}^{2\times n}$, and the camera intrinsics $K^{\text{gen}}$, we align the ground-truth 3D landmarks with the generated 2D landmarks by estimating a rigid transformation $(\mathbf R_t^{\text{al}}, \mathbf t_t^{\text{al}})$ through a perspective-$n$-point (PnP) problem:
\begin{equation}
\small
\begin{aligned}
(\mathbf{R}_t^{\mathrm{al}}, \mathbf{t}_t^{\mathrm{al}})
=
\operatorname*{arg\,min}_{
    \mathbf{R}\in\mathrm{SO}(3),\,
    \mathbf{t}\in\mathbb{R}^{3}
}
\sum_{i=1}^{n}
m_{i,t}
\left\|
d_{t,i}^{\mathrm{gen}}
-
\pi\!\left(
K^{\mathrm{gen}},
\mathbf{R}X_{t,i}+\mathbf{t}
\right)
\right\|_2^2,
\end{aligned}
\label{eq:pilmd_alignment}
\end{equation}
where $m_{i,t}\in\{0,1\}$ indicates whether landmark $i$ is valid and $\pi(\cdot)$ denotes perspective projection. Using the estimated rigid transformation, the aligned projection of landmark $i$ is 
\begin{equation}
\small
\hat{d}_{t,i}=
\pi\!\left(
K^{\mathrm{gen}},
\mathbf{R}_t^{\mathrm{al}}X_{t,i}
+
\mathbf{t}_t^{\mathrm{al}}
\right).
\label{eq:pilmd_projection}
\end{equation}
The frame-level PI-LMD is then defined as
\begin{equation}
\small
\mathrm{PI\text{-}LMD}_t =
\frac{1}{Z_t}
\sum_{i=1}^{n}
m_{i,t}
\left\|
d_{t,i}^{\mathrm{gen}}-\hat{d}_{t,i}
\right\|_2,
Z_t=\sum_{i=1}^{n}m_{i,t}.
\label{eq:pilmd}
\end{equation}

For a sequence, PI-LMD is averaged over all valid frames. Because the alignment is restricted to a rigid transformation, PI-LMD factors out differences in head rotation and translation while retaining residual errors caused by non-rigid facial deformation. It therefore measures pose-normalized facial landmark fidelity and supports the evaluation of one-to-many talking head generation.

\subsection{Experiments}

\subsection{Experimental Setup} We detect and crop the face region per frame using MediaPipe~\cite{lugaresi2019mediapipe} and resize the resulting images to $512\times512$. Eye, mouth, and full-face masks are obtained using off-the-shelf face parsing methods~\cite{bulat2017far,EasyPortrait}. Following MEAD and EmoTalk3D, the recordings of each participant are divided by duration into training, validation, and test sets using a 70\%/10\%/20\% split.

For EDTalk and TalkingGaussian, we use their official implementations and train them on the same person specific data splits, with the remaining settings following their original configurations. For the annotation aware baseline, the three Gaussian branches are trained independently for 50k iterations and subsequently fine-tuned jointly for 10k iterations. The head pose, gaze, and blink generators are trained separately using teacher forcing, with head pose and gaze normalized using the training set statistics. Each model is trained once, and stochastic results are averaged over three independent inference runs.

We evaluate image quality using PSNR, SSIM, LPIPS, and FID, and audio--lip synchronization using the SyncNet confidence score. LMD is reported when the evaluated output uses the recorded head pose, while PI-LMD is used for stochastic generation in which the generated head pose may differ from the recorded trajectory.

\begin{table*}[t]
    \centering
    \small
    \setlength{\tabcolsep}{7pt}
    \begin{tabular}{lcccccc}
        \toprule
        & \multicolumn{4}{c}{Image Quality}
        & \multicolumn{1}{c}{Lip Synchronization}
        & \multicolumn{1}{c}{Motion} \\
        \cmidrule(lr){2-5}
        \cmidrule(lr){6-6}
        \cmidrule(lr){7-7}
        Method
        & PSNR $\uparrow$
        & SSIM $\uparrow$
        & LPIPS $\downarrow$
        & FID $\downarrow$
        & Sync-C $\uparrow$
        & LMD $\downarrow$ \\
        \midrule
        TalkingGaussian~\cite{li2024talkinggaussian}
        & 33.667
        & 0.959
        & 0.023
        & 15.294
        & 4.105
        & 3.1763 \\
        Ours (deterministic)
        & \textbf{34.300}
        & \textbf{0.963}
        & \textbf{0.021}
        & \textbf{12.670}
        & \textbf{4.592}
        & \textbf{2.9950} \\
        \bottomrule
    \end{tabular}
    \caption{Deterministic baseline performance on DYNAMITE.
    The annotation aware baseline improves all reported metrics over
    TalkingGaussian~\cite{li2024talkinggaussian}.}
    \label{tab:deterministic_comparison}
\end{table*}

\begin{table*}[t]
    \centering
    \begin{minipage}[t]{0.50\textwidth}
        \centering
        \small
        \setlength{\tabcolsep}{5pt}
        \begin{tabular}{@{}lccc@{}}
            \toprule
            Method
            & FID $\downarrow$
            & Sync-C $\uparrow$
            & PI-LMD $\downarrow$ \\
            \midrule
            EDTalk~\cite{tan2024edtalk}
            & 17.808
            & \textbf{4.873}
            & 6.536 \\
            Ours (stochastic)
            & \textbf{15.074}
            & 4.363
            & \textbf{6.222} \\
            \bottomrule
        \end{tabular}
        \caption{Stochastic comparison with EDTalk on DYNAMITE.}
        \label{tab:stochastic_comparison}
    \end{minipage}
    \hfill
    \begin{minipage}[t]{0.48\textwidth}
        \centering
        \small
        \setlength{\tabcolsep}{5pt}
        \begin{tabular}{@{}lcc@{}}
            \toprule
            Configuration
            & FID $\downarrow$
            & PI-LMD $\downarrow$ \\
            \midrule
            Full adapted baseline
            & \textbf{15.074}
            & \textbf{6.222} \\
            Two branches (audio + head pose)
            & 15.555
            & 6.505 \\
            w/o blink conditioning at inference
            & 15.294
            & 6.304 \\
            \bottomrule
        \end{tabular}
        \caption{Effect of annotation-specific components in the adapted baseline.}
        \label{tab:annotation_ablation}
    \end{minipage}
\end{table*}

\subsection{Benchmark Results} 
\begin{figure}[h]
    \centering
    \includegraphics[width=0.3\textwidth]{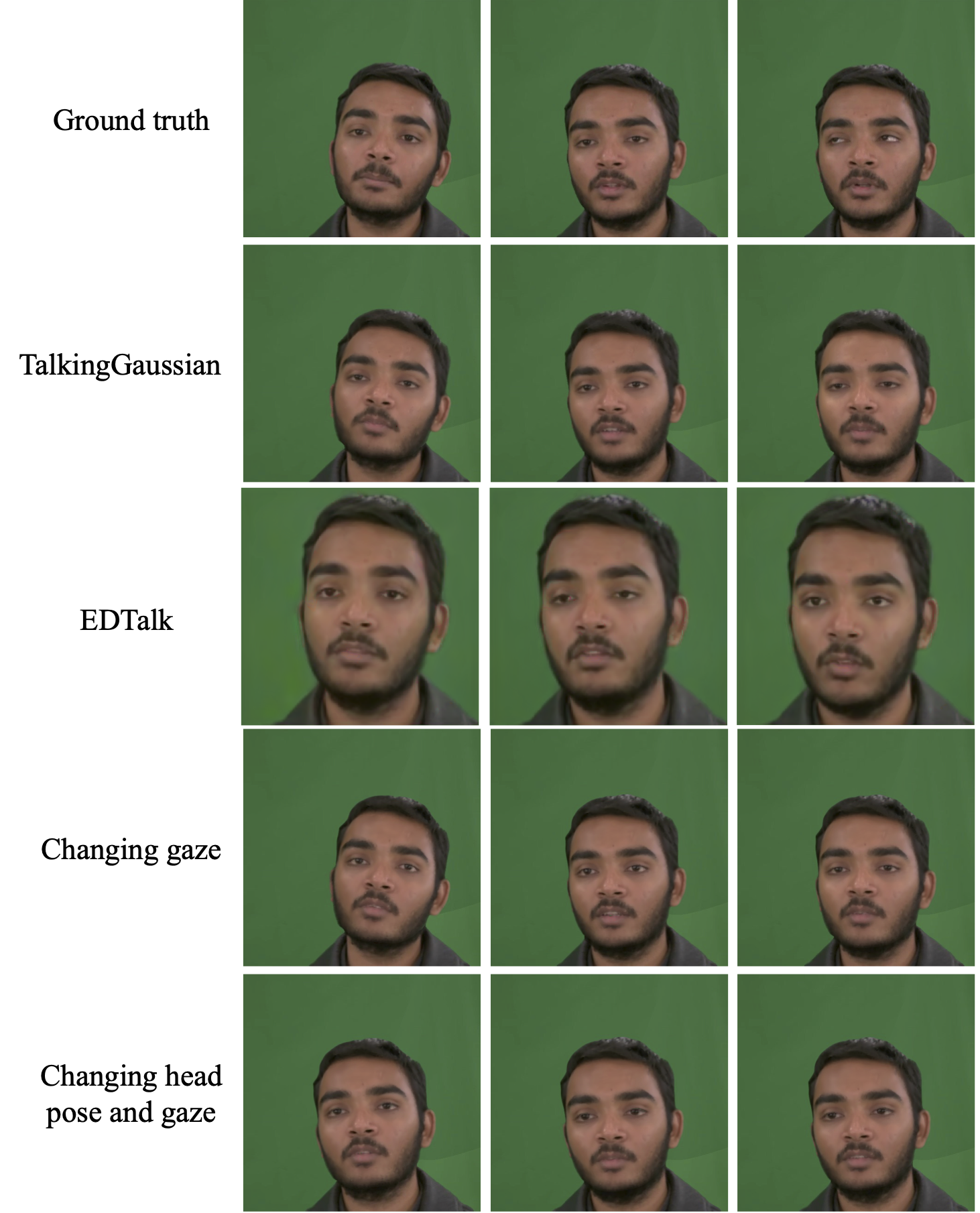}
    \caption{Qualitative comparison. Compared to TalkingGaussian and EDTalk, the adapted baseline supports one-to-many generation with varied gazes and varied head poses. EDTalk is evaluated at its native resolution of $256\times256$ for FID and Sync-C, while its outputs are resized to $512\times512$ for PI-LMD to match the evaluation camera intrinsics. Identifiable human images are excluded from the CC BY 4.0 licence.}
    \label{fig:qualitative}
\end{figure}

We first compare the adapted baseline with TalkingGaussian in a deterministic setting. TalkingGaussian is evaluated using its original audio driven formulation, while our adapted baseline additionally conditions the renderer on the head pose, gaze, blink, and facial motion annotations provided by DYNAMITE. As shown in Table~\ref{tab:deterministic_comparison}, the adapted baseline improves visual quality and facial landmark metrics while retaining comparable lip synchronization. We further evaluate the complete baseline in the stochastic setting, where head pose, gaze, and blink are generated from audio, and compare it with EDTalk. Because the generated head pose may differ from the recorded trajectory, we report PI-LMD rather than directly interpreting standard LMD as facial deformation error. The results in Table~\ref{tab:stochastic_comparison} show the performance of both methods under stochastic motion generation. The adapted baseline achieves lower FID and PI-LMD, while EDTalk obtains a higher SyncNet confidence score. Qualitative examples in Fig.~\ref{fig:qualitative} demonstrate that different samples generated from the same audio produce varied but plausible head pose and gaze trajectories. These results demonstrate the benefit of exploiting the richer supervision provided by DYNAMITE within the adapted baseline. 

\begin{figure*}[t]
    \centering
    \includegraphics[width=0.3\textwidth]{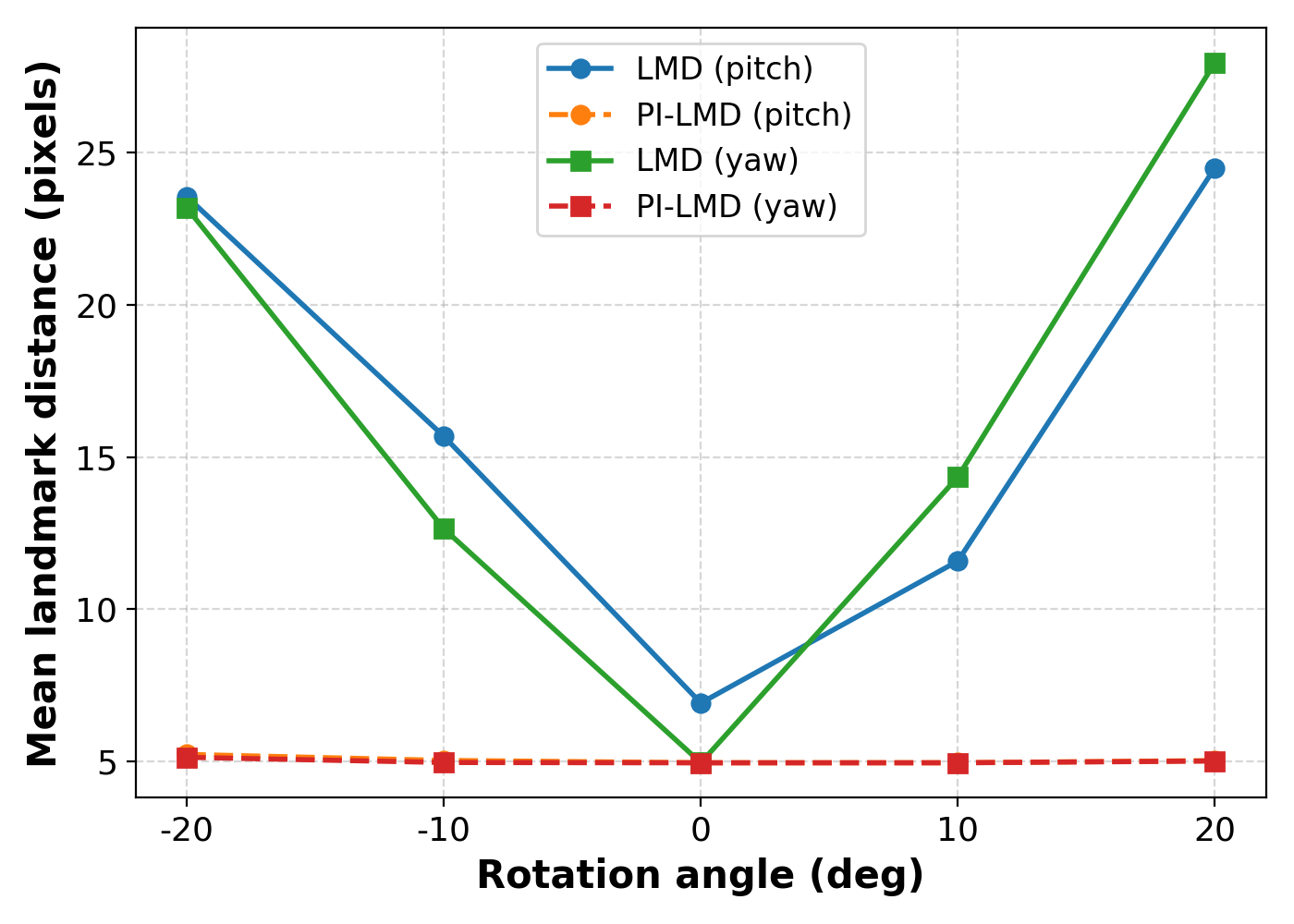}
    \hfill
    \includegraphics[width=0.3\textwidth]{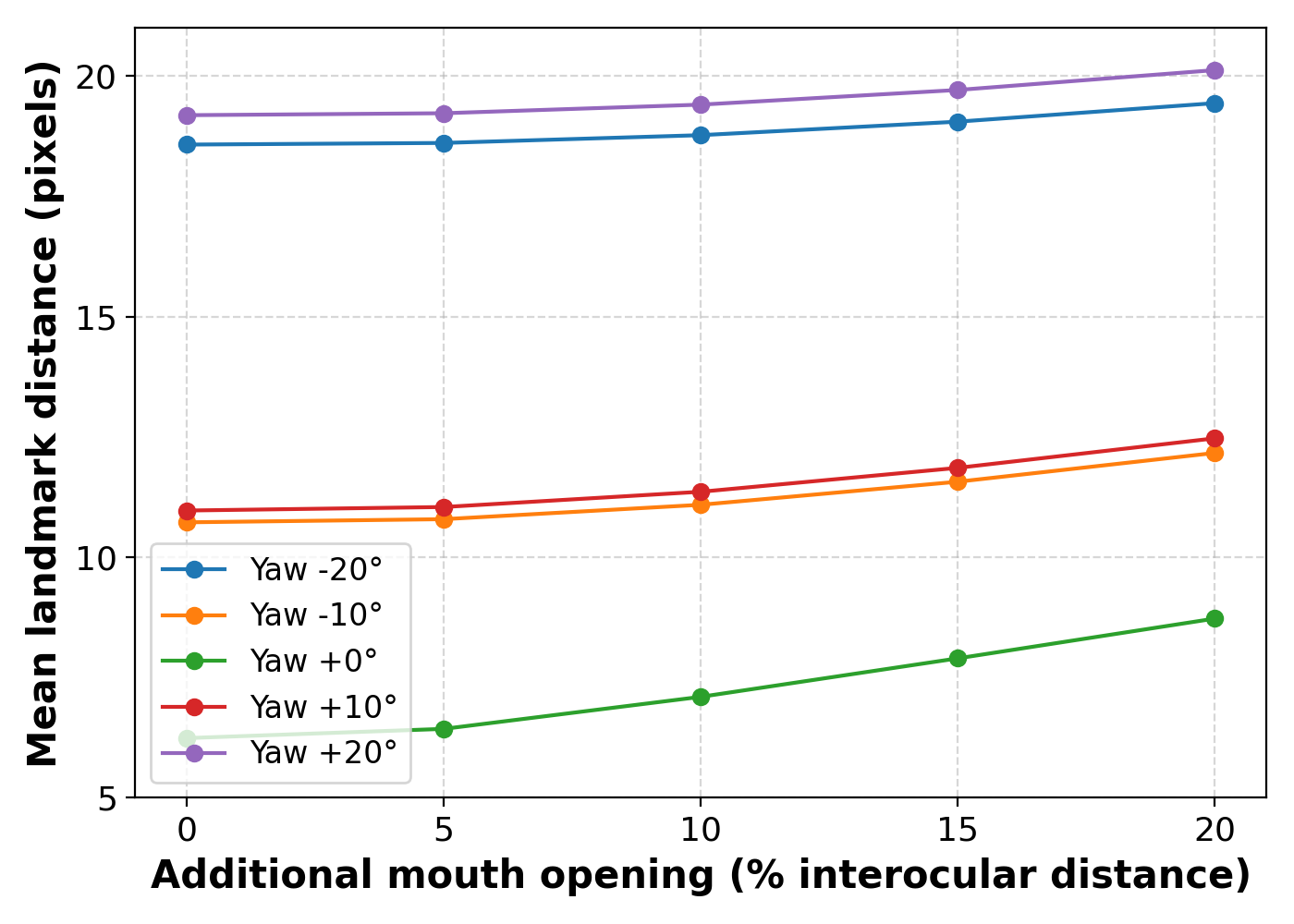}
    \hfill
    \includegraphics[width=0.3\textwidth]{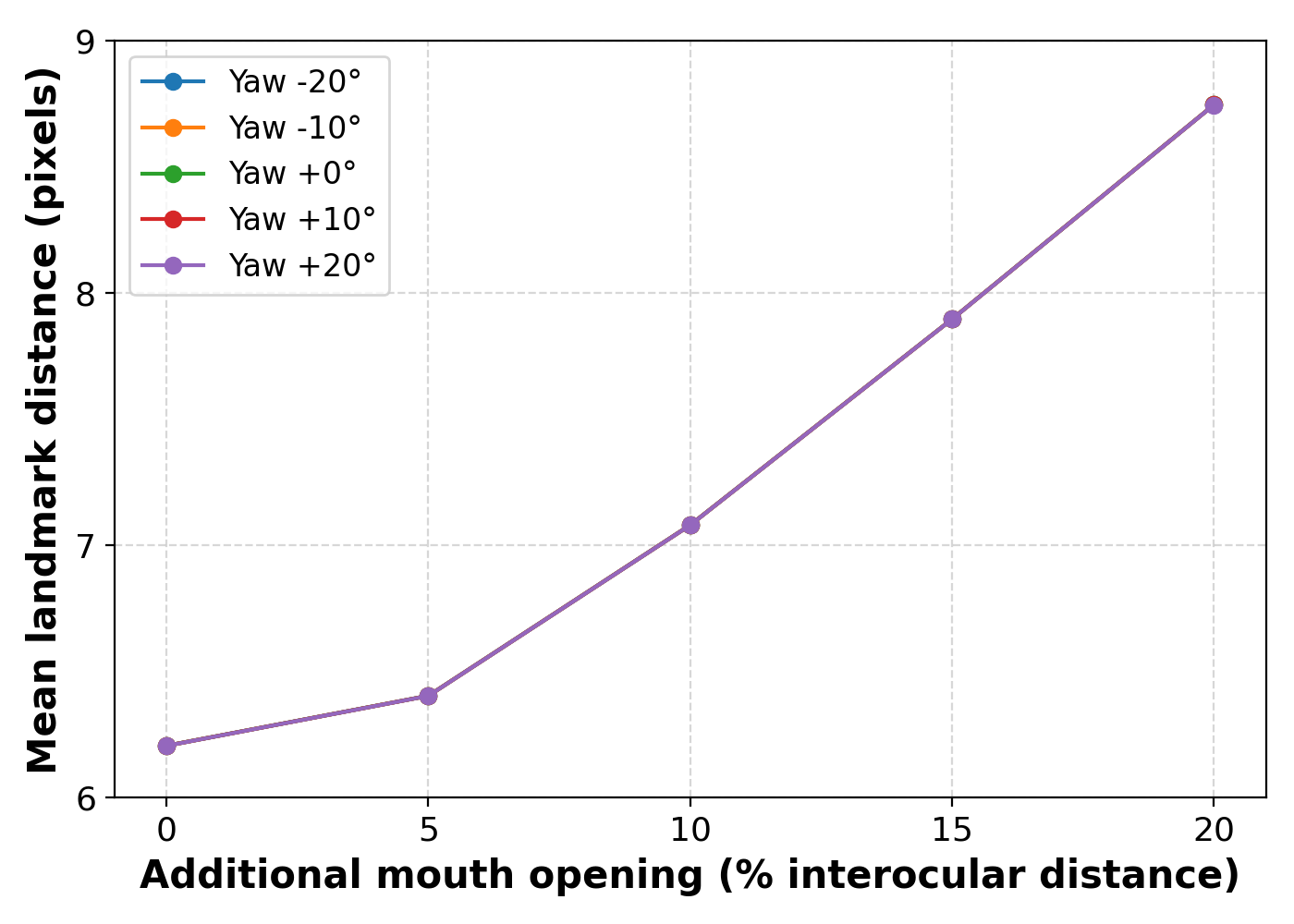}
    \vspace{1pt}
    \makebox[0.3\textwidth]{(a) Rigid pose perturbation}
    \hfill
    \makebox[0.3\textwidth]{(b) LMD under nonrigid deformation}
    \hfill
    \makebox[0.3\textwidth]{(c) PI-LMD under nonrigid deformation}
    \caption{Controlled evaluation of PI-LMD.
    (a) Sensitivity of LMD and PI-LMD to rigid pitch and yaw changes.
    (b) LMD under increasing mouth deformation and different yaw offsets.
    (c) PI-LMD under increasing mouth deformation and different yaw offsets.}
    \label{fig:pilmd_evaluation}
\end{figure*}
\begin{figure}[h]
    \centering
    \includegraphics[width=0.28\textwidth]{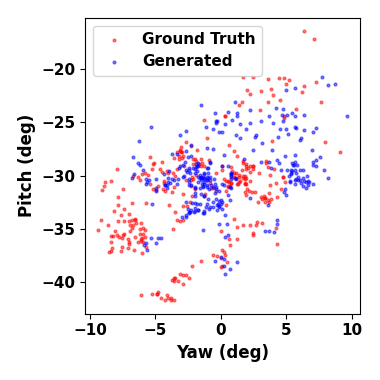}
    \vspace{-0.5em}
    \caption{Visualization of generated and ground-truth gaze distributions for the same subject.}
    \label{fig:generated_gaze_distribution}
\end{figure}
\begin{figure}[h]
    \centering
    \includegraphics[width=0.34\textwidth]{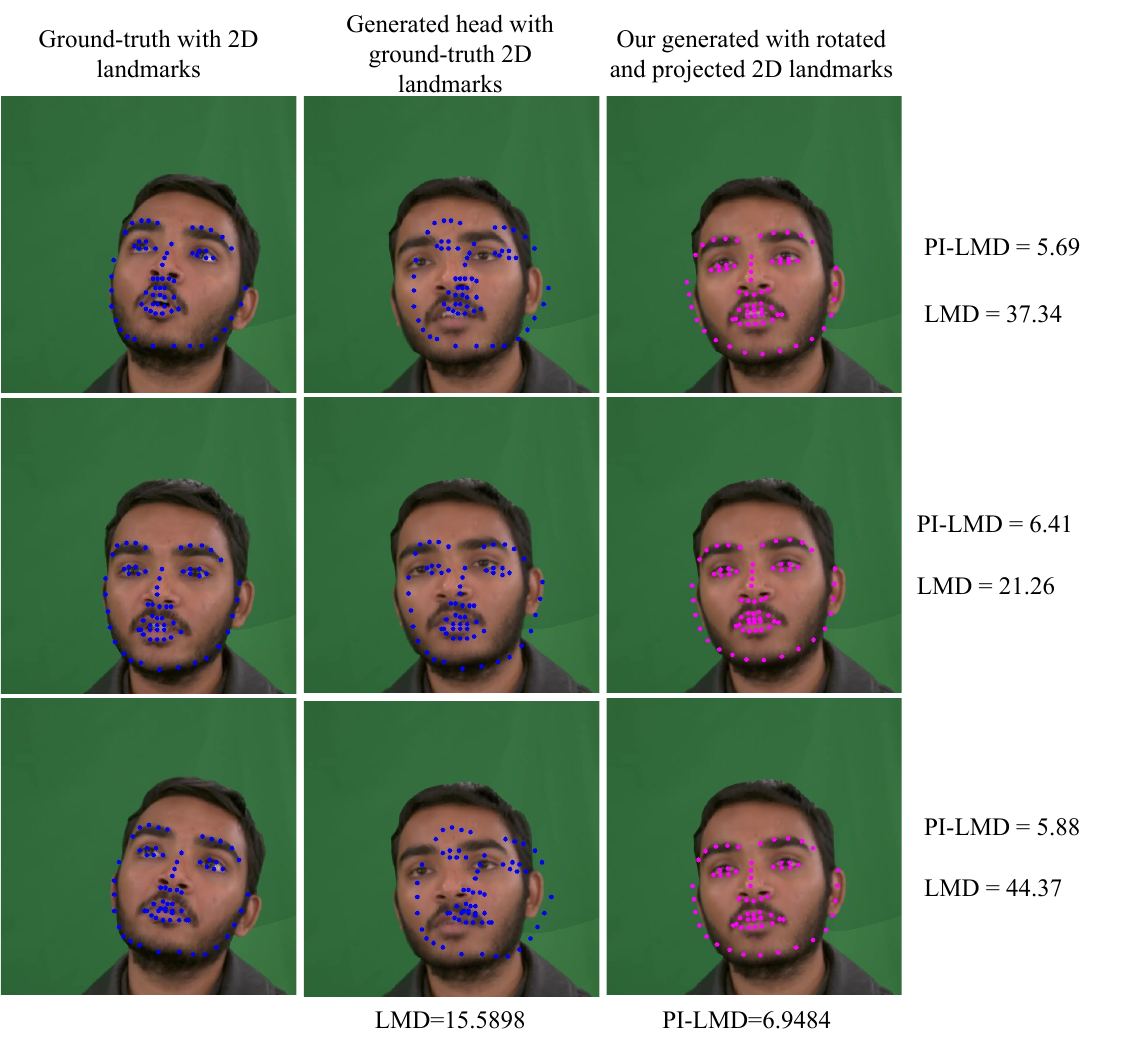}
    \vspace{-0.5em}
    \caption{Qualitative comparison of LMD and PI-LMD. From left to right: the ground-truth frame with detected landmarks, the generated frame with ground-truth landmarks, and the generated frame with pose-aligned projected landmarks. Identifiable human images are excluded from the CC BY 4.0 licence.}
    \label{fig:pilmd}
\end{figure}
\paragraph{Annotation Utility.}
We further examine whether the additional behavioral annotations in DYNAMITE provide useful supervision for talking head generation. In the full model, the eye, mouth, and remaining face branches receive different conditioning signals from audio, head pose, gaze, and blink. As shown in Table~\ref{tab:annotation_ablation}, removing the dedicated eye branch or disabling blink conditioning at inference degrades both FID and PI-LMD. Removing the eye branch reduces the renderer to two branches conditioned on audio and head pose, while eliminating explicit eye region modeling with gaze and blink conditioning. The resulting increase in PI-LMD arises because the eye branch models not only gaze direction, but also eye region geometry and the facial landmarks around the eyes. These results demonstrate that the additional gaze and blink annotations in DYNAMITE provide useful supervision beyond audio and head pose alone.

To further examine whether the gaze supervision is reflected in the generated behavior, Fig.~\ref{fig:generated_gaze_distribution} compares the generated and recorded gaze yaw--pitch distributions for the same subject. The generated samples cover a broad, non-degenerate range that follows the overall distribution of the recorded gaze directions. Together with the benchmark comparisons, these results show that the head pose, gaze, blink, and facial motion annotations in DYNAMITE provide supervision that can be exploited to improve visual quality and pose-normalized facial landmark fidelity.

\subsection{Evaluation of PI-LMD}
As head pose is only weakly determined by audio, the same utterance can correspond to multiple plausible head poses. PI-LMD is designed to avoid penalizing such valid variation while remaining sensitive to facial landmark errors.

Figure~\ref{fig:pilmd} qualitatively illustrates the difference between LMD and PI-LMD. Directly overlaying the ground truth landmarks on a generated frame produces a large apparent error when the generated and recorded head poses differ. After rigid pose alignment, the projected landmarks better match the generated face. This example shows that PI-LMD measures the residual facial geometry discrepancy rather than primarily penalizing the pose difference.

We further evaluate two intended properties of PI-LMD through controlled perturbations. For the rigid head pose sanity check, we rotate the ground truth 3D facial landmarks using yaw and pitch offsets of $\{-20^\circ,-10^\circ,0^\circ,10^\circ,20^\circ\}$ and project them into the image plane. We then compare these projections with the detected 2D landmarks using LMD and PI-LMD. LMD measures the landmark discrepancy under the original pose, whereas PI-LMD first re-estimates the rigid pose before measuring the residual error. As shown in Fig.~\ref{fig:pilmd_evaluation}(a), LMD increases substantially with the pose offset, while PI-LMD remains nearly unchanged, confirming its robustness to rigid head pose variation. To evaluate whether PI-LMD remains sensitive to nonrigid facial changes, we introduce controlled mouth deformations by moving the upper- and lower-lip landmarks in opposite directions, with the deformation magnitude defined as a percentage of the interocular distance. We apply the same deformation under several yaw offsets and compare the projected 3D landmarks with the detected 2D landmarks using both LMD and PI-LMD. Figure~\ref{fig:pilmd_evaluation}(b) shows that LMD varies substantially with yaw, making the effect of the mouth deformation difficult to isolate. In contrast, Fig.~\ref{fig:pilmd_evaluation}(c) shows that PI-LMD remains consistent across yaw angles while increasing with the deformation magnitude. This demonstrates that PI-LMD removes rigid pose discrepancy while preserving sensitivity to nonrigid facial changes. Additional synthetic experiments examining the sensitivity of PI-LMD to landmark detection noise are provided in the appendix.

\subsection{Conclusion}

We introduce DYNAMITE, a calibrated multi-view dataset for audio-driven talking head generation collected through unscripted face-to-face conversations. DYNAMITE provides synchronized audio and video, camera calibration, 3D facial landmarks, head pose, and gaze direction, and captures broader head pose and gaze distributions than screen directed studio datasets. We established an initial person specific benchmark and introduced PI-LMD, which removes rigid head pose discrepancy before measuring facial landmark error. Controlled experiments demonstrate its robustness to rigid head poses and its sensitivity to nonrigid facial deformation. Future work will extend the benchmark to unseen identities and complement PI-LMD with temporal and distributional measures of head pose and gaze naturalness.
\clearpage
\appendix

\twocolumn[
    {\centering
    \LARGE\bfseries Appendix\par
    \vspace{1em}}
]






\section{Dataset Collection and Annotation Details}
\subsection{Capture Hardware \& Geometry}
We record all footage with a calibrated array of 12 synchronized machine-vision cameras equipped with global shutters. Each camera operates at 4K resolution (4096$\times$3008) and 30 fps, with an exposure time of 3399~$\mu$s. The analog gain is set to 20, providing a tradeoff between motion sharpness and sensor noise. All cameras use Sigma 18--35 mm F1.8 DC lenses at 35 mm focal length, providing tight upper-body framing suitable for landmark localization.

The cameras are mounted on a cubic rig ($3.5\times3.5\times2$ m) at three vertical levels: six on top, three in the middle, and three near eye level. This multi-level, wrap-around configuration provides dense frontal and near-frontal coverage for multi-view face reconstruction and gaze estimation (see Fig~\ref{fig:dataset}).

\subsection{Calibration \& Synchronization}
We calibrate all cameras jointly using a CharuCo board ($600\times400$ mm, $14\times9$ grid) with the \emph{Calib} tool, estimating standard pinhole models with radial and tangential distortion. The average RMS reprojection error is 3-4 px (95th percentile $<$10 px) on 4K images, sufficient for accurate multi-view triangulation.

Hardware synchronization uses Precision Time Protocol (PTP), with a maximum inter-camera offset $<$6 $\mu$s—negligible compared to exposure time (3399 $\mu$s) and frame interval (33.3 ms). Audio-visual sync is achieved via a timecode generator feeding the same LTC signal to both audio interface and the PTP master camera, yielding alignment $<$1/60 s.

\subsection{Annotation Pipeline}
\subsubsection{Facial landmark and gaze extraction.}
We first crop and resize face regions to $512\times512$ using MediaPipe face detection, then run OpenFace 2.0~\cite{Baltrusaitis2018OpenFace2} to extract 68-point 2D landmarks, per-eye gaze vectors, and action units. Crop coordinates are recorded to map landmarks back to original 4K resolution.

\subsubsection{3D landmark triangulation and smoothing.}
For each frame, we triangulate 2D landmarks from all 12 views using EasyMocap~\cite{shuai2022multinb} with calibrated intrinsics and extrinsics, yielding 3D landmarks of shape $(T, 68, 3)$. A Savitzky-Golay filter is applied temporally to reduce jitter while preserving natural motion.

\subsubsection{Head pose estimation.}
We define a local head coordinate system per frame using outer eye corners and nose tip. Let $p_r$, $p_l$ be eye corners, $p_{nose}$ the nose tip. The $x$-axis is $p_r - p_l$, $z$-axis is $p_{nose} - p_{eye-mid}$, and $y$-axis is their cross product. Head center $c_{head}$ is the mean of a rigid landmark subset.

Head poses are expressed in main camera coordinates (the front camera opposite participants):
\begin{equation}
    R_t = R_{main} R_{head\rightarrow cam,t}, \quad c_t = R_{main} c_{head,t},
\end{equation}
where $R_{main}$ is the main camera's extrinsic rotation.

\subsubsection{Multi-view gaze unification.}
For each camera, OpenFace provides one gaze vector per eye, which we average and normalize. Using extrinsics, we map each camera's gaze to main camera coordinates. Frames with blinks (AU45) are excluded. We require at least three valid views per frame and compute a confidence-weighted spherical average, rejecting outliers $>20^\circ$ from the provisional mean.

The resulting gaze $g_t^{main}$ is transformed to head coordinates via:
\begin{equation}
    g_t^{head} = R_t^T g_t^{main},
\end{equation}
where $R_t$ is head-to-main rotation. Short gaps ($\leq$5 frames, non-blink) are interpolated via spherical linear interpolation and marked with an interpolation mask.

Although multi-view aggregation improves robustness to view-specific estimation errors, it cannot rule out systematic gaze estimation bias in the absence of independent eye tracker ground truth.

\subsection{Dataset Statistics}
\subsubsection{Segment length distribution.}
\begin{figure}[ht]
    \centering
    \includegraphics[width=0.45\textwidth]{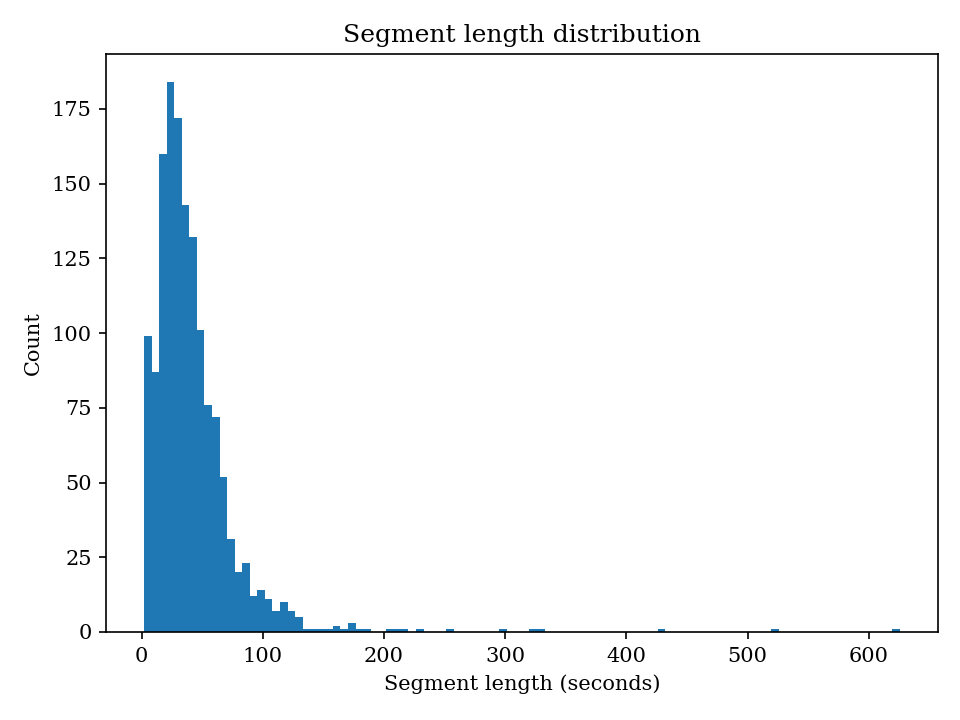}
    \caption{Distribution of segment lengths.}
    \label{fig:segment}
\end{figure}

After removing silence and facilitator speech, segments range from 1.9 to 625.4 seconds (median 34.1 s, 10th/90th percentiles: 11.7/73.0 s), providing a mix of short and medium clips for temporal modeling (Fig.~\ref{fig:segment}).

\subsubsection{Qualitative comparison.}
\begin{figure*}[t]
    \centering
    \includegraphics[width=0.95\linewidth]{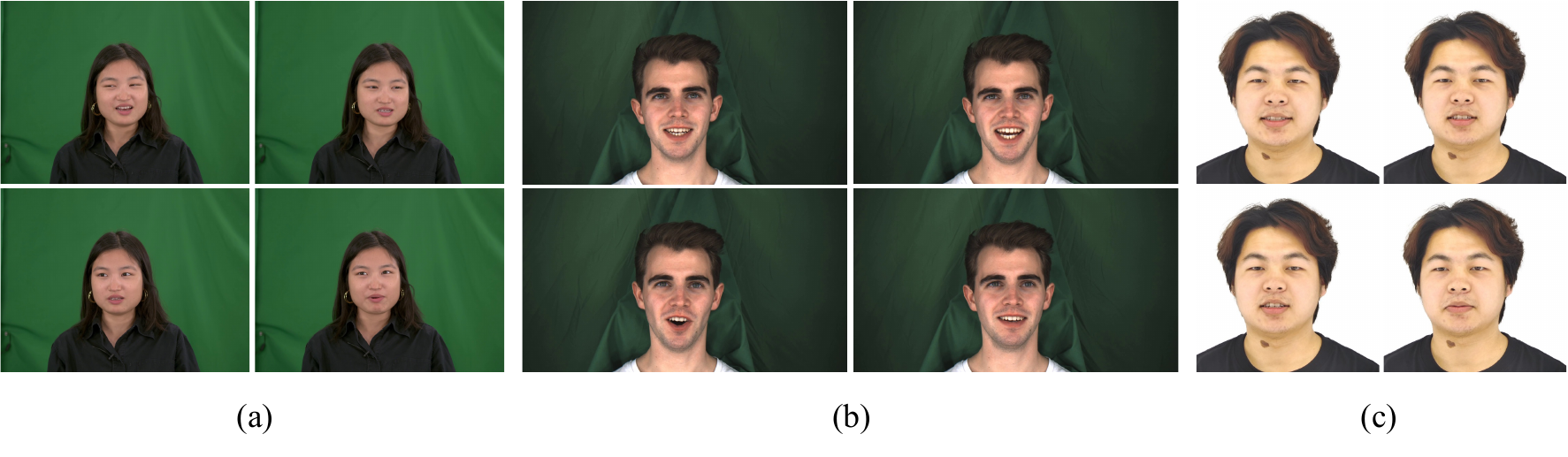}
    \caption{Visual comparison of talking head datasets. (a) Examples from our DYNAMITE exhibit natural head pose variations and diverse gaze directions.(b) MEAD~\cite{wang2020mead} and (c) EmoTalk3D~\cite{he2024emotalk3d} show constrained head poses and narrow gaze ranges typical of scripted reading setups. Identifiable human images are excluded from the CC BY 4.0 licence.}
    \label{fig:dataset_example_compare}
\end{figure*}

The conversation-driven design successfully elicits a wide and natural distribution of head poses and gaze directions. In contrast, existing scripted-reading datasets exhibit notably narrower gaze and head ranges. See the comparison in Fig.~\ref{fig:dataset_example_compare}. 

\subsection{Segment Construction and Data Splits}

The continuous recordings are divided into participant speaking segments after excluding facilitator speech and non-speech intervals. The same temporal boundaries are applied to the synchronized video, audio, and frame-level annotations to preserve alignment across modalities.

The benchmark follows a person-specific evaluation protocol. For each evaluated participant, the training and test sets therefore contain recordings of the same identity but use disjoint temporal sequences. The same fixed splits are used for all compared methods. The exact sequence identifiers assigned to each split will be included with the released dataset and evaluation code.

\subsection{Dataset Access and Intended Use}

The designated repository for DYNAMITE is
4TU.ResearchData. Access is free of charge for
approved research use. Unrestricted public download is not possible because the dataset contains identifiable video and audio recordings of human participants. Applicants will be required to agree to the dataset licence and use the data only for the permitted research purposes specified in the access agreement. The application procedure and complete licence terms will be provided with the dataset release.

\section{Adapted Baseline Details}
\begin{figure*}[t]
    \centering
    \includegraphics[width=0.9\linewidth]{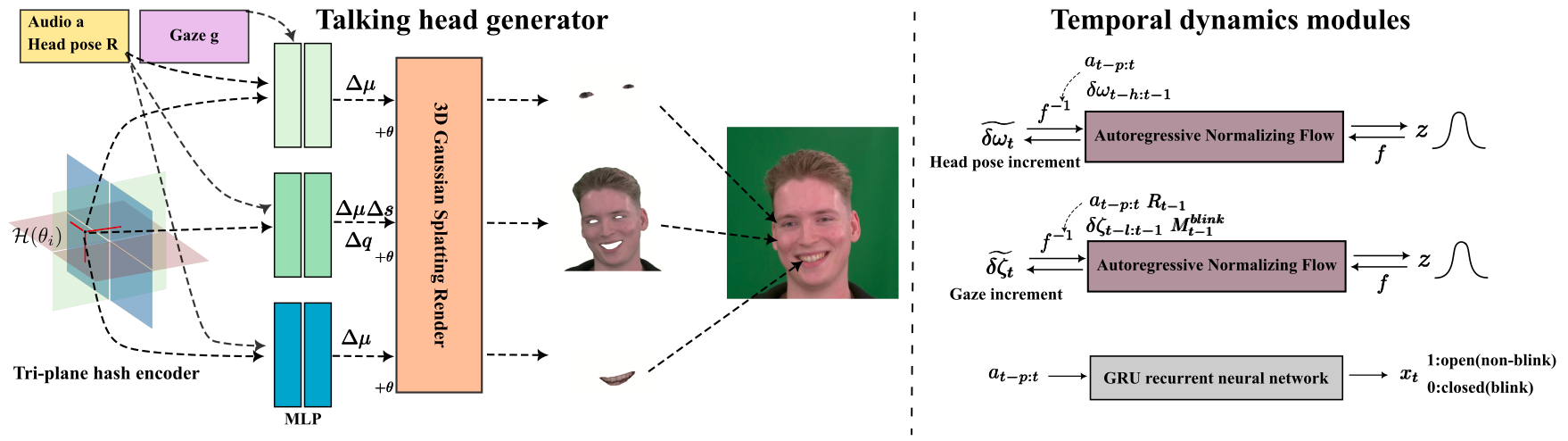}
    \caption{Two components of our adapted baseline model. Left: a three-branch deformable 3D Gaussian Field generator that separately handles eyes, mouth, and the remaining face region, conditioned on audio, head pose and gaze. Right: the head pose, gaze, and blink mask generators, shown from top to bottom. The head pose and gaze generators use autoregressive normalizing flows to generate temporal increments, whereas the blink module uses an RNN conditioned on audio. Identifiable human images are excluded from the CC BY 4.0 licence.}
    \label{fig:baseline}
\end{figure*}

\subsection{Talking Head Generator}
We adapt the TalkingGaussian framework, decomposing the head into three dedicated branches for the eyes, mouth and the remaining face inspired by~\citet{li2024talkinggaussian} and~\citet{ruzzi2023gazenerf}. Our three-branch design extends prior two-branch approaches and is motivated by the distinct dynamics of facial regions: audio reliably drives mouth motion, whereas head pose and gaze are only weakly correlated with speech~\cite{Munhall2004-mk,cvejic2010prosody,nakano2010eyeblink,sadoughi2016head}.

\subsubsection{Deformable Gaussian fields.}
Following TalkingGaussian~\cite{li2024talkinggaussian}, we model facial motion using deformable Gaussian radiance fields. Our generator begins with a canonical Gaussian field, where each primitive $G_i^{can}$ is parameterized by $\theta_i^{can} = \{\mu_i^{can}, q_i^{can}, s_i^{can}, c_i^{can}, \alpha_i^{can}\}$, representing center, rotation, scale, color and opacity. We coarsely initialize the canonical fields by optimizing
them against randomly sampled talking head video frames. 

To model dynamic facial motions, we build continuous deformation fields using a tri-plane hash encoder $\mathcal{H}$~\cite{li2023efficient} and an MLP decoder. For each branch $B \in \{\text{mouth}, \text{eyes}, \text{face}\}$, given conditioning signals $C_B$, the deformation $\delta_i^B$ for each Gaussian primitive is:
\begin{equation}
    \delta_i^B = \text{MLP}_B(\mathcal{H}^B(\theta_i^{can})\oplus C_B),
\end{equation}
where $\oplus$ represents concatenation. The specific conditioning signals and predicted deformation parameters vary by branch:
\begin{itemize}
    \item \textbf{Mouth branch:} Predicts only translation $\Delta\mu_i$, conditioned on audio $a$ and head pose $R$: $C_{\text{mouth}} = a \oplus R$, $\delta_i^{\text{mouth}} = \{\Delta\mu_i\}$. 
    \item \textbf{Eyes branch:} Predicts only translation $\Delta\mu_i$, conditioned on audio $a$, head pose $R$, and gaze direction $g$: $C_{\text{eyes}} = a \oplus R \oplus g$, $\delta_i^{\text{eyes}} = \{\Delta\mu_i\}$. The absence of gaze $g$ signals a blink; we exclude blinking frames from training this branch.
    \item \textbf{Face branch:} Predicts translation $\Delta\mu_i$, scale $\Delta s_i$, and rotation $\Delta q_i$, conditioned on audio $a$, head pose $R$, blink signal $b$, and upper-face expression $e$ (7 action units~\cite{ekman1978facial}): $C_{\text{face}} = a \oplus R \oplus b \oplus e$, $\delta_i^{\text{face}} = \{\Delta\mu_i, \Delta s_i, \Delta q_i\}$.
\end{itemize}

The deformed Gaussian primitives are represented by $\theta_i^{def} = \{\mu_i^{can}+\Delta\mu_i, q_i^{can}+\Delta q_i, s_i^{can}+\Delta s_i, c_i^{can}, \alpha_i^{can}\}$, where unchanged parameters are inherited from the canonical field.

\subsubsection{Rendering.} Given the deformed Gaussian primitives $\theta_i^{def}$, each primitive defines a density function $
    \mathcal{G}_i = \exp(-\frac{1}{2}(\mathrm{x}-\mu_i^{def})^T\Sigma_i^{-1}(\mathrm{x}-\mu_i^{def}))$,
where $\Sigma$ represents the 3D covariance matrix, related to the scale $s$ and rotation $q$. It controls the spatial extent and orientation of the Gaussian around point $\mathrm{x}$~\cite{kerbl20233d}. To render the final image, we need to project the Gaussians onto the 2D image plane. Using the view ray associated to a pixel $\mathrm{p}$, intersecting $\mathrm{K}$ Gaussians, the final pixel color and opacity are:
{
\scriptsize
\begin{equation}
    \mathcal{C}(\mathrm{p}) = \sum_i^\mathrm{K}c_i\Tilde{\alpha}_i\prod_{j=1}^{i-1}(1-\Tilde{\alpha}_j), \Tilde{\alpha}_i=\alpha_i\Tilde{\mathcal{G}_i}, \quad \mathcal{A}(\mathrm{p}) = \sum_i^\mathrm{K}\Tilde{\alpha}_i\prod_{j=1}^{i-1}(1-\Tilde{\alpha}_j),
\end{equation}
}
where $\Tilde{\alpha}_i$ and $\Tilde{\mathcal{G}}_i$ are the projected opacity and density of Gaussian $\theta_i^{def}$.

We assume the eye and mouth regions lie behind the main face region in the rendering order. The final color $\mathcal{C}$ of pixel $\mathrm{p}$ can be rendered by:
\begin{equation}
\begin{aligned}
\mathcal{C}_{\text{head}}(\mathbf{p})
={}& \mathcal{C}_{\text{face}}(\mathbf{p}) + \bigl(1-\mathcal{A}_{\text{face}}(\mathbf{p})\bigr)
   \mathcal{C}_{\text{mouth}}(\mathbf{p}) \\
&+ \bigl(1-\mathcal{A}_{\text{face}}(\mathbf{p})\bigr)
   \mathcal{C}_{\text{eyes}}(\mathbf{p}).
\end{aligned}
\end{equation}

\subsubsection{Training details.}
The full process can be divided into three sequential stages.

\textbf{Initialization.} We first learn a coarse canonical representation by optimizing the rendered canonical image $\mathcal{I}^{can}$ against masked ground-truth $\mathcal{I}_{\text{mask}}$ using 
{\small
\begin{equation}
    \mathcal{L}_1(\mathcal{I}^{can},\mathcal{I}_{\text{mask}}) + \lambda \mathcal{L}_{\text{D-SSIM}}(\mathcal{I}^{can},\mathcal{I}_{\text{mask}}).
\end{equation}
}


\textbf{Deformation learning.} After initialization, we then introduce the deformation network, applying predicted $\delta$ to the canonical field. The deformed image $\mathcal{I}^{def}$ is optimized with the same loss against $\mathcal{I}_{\text{mask}}$.


\textbf{Fine-tuning.} Finally, we fine-tune only the color parameters to fuse the three branches. The reconstruction loss is computed between the final rendered image and the ground-truth video frames $\mathcal{I}$, incorporating an additional LPIPS term to improve perceptual quality:
{\small
\begin{equation}
    \mathcal{L}_1(\mathcal{I}_{\text{head}},\mathcal{I})+ \lambda \mathcal{L}_{\text{D-SSIM}}(\mathcal{I}_{\text{head}},\mathcal{I}) + 
    \eta \mathcal{L}_{\text{LPIPS}}(\mathcal{I}_{\text{head}},\mathcal{I}).
    \label{eq:loss}
\end{equation}
}

\subsection{Temporal Dynamics Modules}
We train the talking head generator deterministically, conditioned on ground-truth head pose $R$ and gaze direction $g$. To enable one-to-many mapping at inference, we separately train autoregressive normalizing flows (ARNF) to synthesize stochastic trajectories for $R$ and $g$. The generated signals are not used during generator training, and they are only combined with the audio at inference time to condition the generator branches.

\subsubsection{Preliminaries: Autoregressive normalizing flows.}
Normalizing flows~\cite{dinh2016density,dinh2014nice,rezende2015variational} model a target distribution $p_X$ by learning an invertible transformation $f_\theta$ from a simple base distribution $p_Z$ (e.g., standard Gaussian): $x = f_\theta^{-1}(z), z_t\sim\mathcal{N}(0,I)$. Training minimizes the negative log-likelihood
derived from the change-of-variables formula:
{\small
\begin{equation}
\label{eq:nll}
\mathcal{L}_\theta =
-\frac{1}{N}
\sum_{t=1}^N
\left[
\log p_Z\!\big(f_\theta(x_t)\big)
+
\log\left|
\det J_{f_\theta}(x_t)
\right|
\right].
\end{equation}}
where $J_{f_\theta}$ is the Jacobian. Autoregressive flows~\cite{kingma2016improved} factorize each dimension conditioned on previous ones, making them suitable for sequential data.

\subsubsection{Head pose and gaze generator.}
We use ARNF to model both head pose and gaze as stochastic processes. For head pose, we predict rotation increments $\delta\omega\in\mathbb{R}^3$ in the Lie algebra (so(3)); for gaze, we predict 2D tangent-plane increments $\zeta_t$ relative to previous gaze $g_{t-1}\in\mathbb{S}^2$. The autoregressive flow captures dependencies across dimensions (e.g., between roll, pitch, and yaw) via its factorization, ensuring that correlations within each pose/gaze sample are preserved.

Both generators take condition $c_t$ (prosodic audio features $a_{t-p:t}$ and other conditions) to generate a sample via $f_\theta^{-1}$:
\begin{equation}
    \Tilde{\delta\omega_t} = f_\theta^{-1}(z_t|c_t^{\text{head}}), \quad
    \Tilde{\delta\zeta_t} = f_\theta^{-1}(z_t|c_t^{\text{gaze}}), \quad z_t\sim\mathcal{N}(0,I),
\end{equation}
where $c_t^{\text{head}}$ includes the past head pose increments $\delta\omega_{t-h:t-1}$, and $c_t^{\text{gaze}}$ includes head pose $R_{t-1}$, blink mask $M_{t-1}^{\text{blink}}$, and past gaze increments $\delta\zeta_{t-l:t-1}$. Both follow training objective Eq.~\ref{eq:nll}. At inference, increments accumulate to $\hat{R}_t$ and $\hat{g}_t$, which condition the generator branches alongside audio later.

\subsubsection{Blink mask generator.} 
Blinks are modeled as binary states using a GRU that outputs frame-wise blink probabilities from prosodic audio features only. The network predicts logits $x_t$, converted to binary open/close at inference with a threshold and refractory period to avoid unrealistic rapid blinking. Training uses class-weighted binary cross-entropy to handle class imbalance (brief blinks):
{\small
\begin{equation}
    \mathcal{L}_{\text{blink}} = -\frac{1}{N}\sum_{t=1}^N[w y_t \log(\sigma(x_t)) + (1-y_t)\log(1-\sigma(x_t))],
\end{equation}}
where $w=N_{\text{close}}/{N_{\text{open}}}$ balances open ($y_t=1$) and closed states.

\subsubsection{Inference pipeline.} 
The three modules are trained independently with teacher forcing on ground-truth labels. At inference, they are executed sequentially to produce the full conditioning signal for the generator: (i) Blink mask $\hat{M}^{\text{blink}}$ and head pose $\hat{R}$ are predicted from audio; (ii) Gaze $\hat{g}$ is predicted conditioned on audio, $\hat{M}^{\text{blink}}$, and $\hat{R}$. (iii) The predicted $\hat{R}$, $\hat{g}$, and $\hat{M}^{\text{blink}}$ are combined with audio features to condition the three-branch generator.
This cascade ensures that all generated non-verbal signals are consistent and can drive the generator alongside the audio input.

\section{Head Pose and Gaze Representations}
\subsection{Representations for conditioning the three branches}
\subsubsection{Head Pose.} We condition the three branches on the absolute head orientation per frame, which is encoded as an axis-angle so(3) vector in radians, $R_t$. This representation is chosen for its simplicity and continuity properties, while parameterizations such as Euler angles and quaternions are avoided due to well-known limitations including gimbal lock singularities and discontinuities at antipodal points~\cite{zhou2019continuity,grassia1998practical,huynh2009metrics}. Rather than using raw absolute values directly, we compute the dataset statistics over the training split and applied z-score normalization to each component. 

\subsubsection{Gaze.} In contrast to the three-degree-of-freedom (DoF) head pose representation, gaze direction is represented as a unit 3D vector on the sphere $S^2$ with two DoFs~\cite{mardia2009directional,pan2024s3}. This camera-agnostic representation has become standard in gaze estimation literature~\cite{fischer2018rt,kellnhofer2019gaze360,krafka2016eye}. Alternative representations such as pitch-yaw angles suffer from wrap-around artifacts and convention dependencies, while image-plane $(u,v)$ displacement vectors are inherently camera-dependent. Similar to head pose processing, we standardized gaze vectors using training set statistics.

\subsection{Increment parameterization for autoregressive normalizing flow training}
Modeling raw absolute head pose $R\in SO(3)$ and gaze $g\in S^2$ directly presents challenges due to the curved nature of these manifolds, which introduce periodicity and constraints that complicate optimization. To address this, the autoregressive normalizing flow modules are trained on per-frame increments, with absolute values recovered through integration\cite{grassia1998practical,sola2018micro}. This approach makes local targets that are approximately Gaussian distributed and invariant to initial poses, resulting in more stable optimization and well-behaved likelihoods~\cite{papamakarios2021normalizing}.

\subsubsection{Head Pose.} The model predicts axis-angle increment $\omega_t\in R^3$ between consecutive frames. The absolute head pose $R_t$ is constructed via exponential map integration:
\begin{equation}
    R_t=\exp(\omega_t)R_{t-1},
\end{equation}
where $R_{t-1}$ denotes absolute head pose from the previous frame $t-1$\cite{grassia1998practical}. This formulation ensures the reconstructed poses remain on the $SO(3)$ manifold.

\subsubsection{Gaze} For gaze direction, the model predicts a 2D tangent-plane increment $\zeta_t$ at the previous gaze direction $g_{t-1}$. The absolute gaze direction $g_t$ is constructed using spherical interpolation:
\begin{equation}
    g_t =
    \cos\!\left(\left\lVert \zeta_t \right\rVert\right) g_{t-1}
    +
    \sin\!\left(\left\lVert \zeta_t \right\rVert\right)
    \frac{\tilde{\zeta}_t}
    {\left\lVert \zeta_t \right\rVert},
\end{equation}

where $\tilde{\zeta_t}$ is the 3D lift of $\zeta_t$ into the tangent plane at $g_{t-1}$\cite{mardia2009directional,sola2018micro}. During blink events, the delta update is skipped, $g_t = g_{t-1}$.

\section{Additional PI-LMD Experiments}
\subsection{Recap and Implementation}
For completeness, we restate the PI-LMD computation here. Let
\begin{itemize}
    \item $X_t\in \mathbb{R}^{N\times3}$: reference 3D landmarks at frame $t$, from the lifted facial landmarks,
    \item $d_t\in \mathbb{R}^{N\times2}$: 2D landmarks at frame $t$ from the generated video,
    \item $K\in\mathbb{R}^{3\times3}$: camera intrinsic matrix.
\end{itemize}
For each frame $t$, we estimate the rigid head pose $(\mathbf R_t, \mathbf{t}_t)$ by solving a PnP problem
\begin{equation}
(\mathbf R_t, \mathbf{t}_t)
= \arg\min_{\mathbf R \in \mathrm{SO}(3),\, \mathbf{t} \in \mathbb{R}^3}
\sum_{i=1}^N
\left\|
\pi\!\left(K \big(\mathbf R\,\mathbf{X}_{t,i} + \mathbf{t}\big)\right)
- \mathbf{d}_{t,i}
\right\|_2^2,
\label{eq:pi_lmd_pnp}
\end{equation}
where $\mathbf{X}_{t,i}$ and $\mathbf{d}_{t,i}$ denote the $i$-th 3D and 2D landmark at frame $t$, respectively, and
$\pi([u, v, w]^\top) = (u/w,\, v/w)^\top$ denotes perspective division.

Using the optimal pose $(\mathbf R_t, \mathbf{t}_t)$, we reproject the 3D landmarks into the image and define the
per-frame pose-invariant landmark distance (PI-LMD) as
\begin{equation}
\ell_t
= \frac{1}{N}
\sum_{i=1}^N
\left\|
\pi\!\left(K \big(\mathbf R_t\,\mathbf{X}_{t,i} + \mathbf{t}_t\big)\right)
- \mathbf{d}_{t,i}
\right\|_2.
\label{eq:pi_lmd_frame}
\end{equation}
Finally, the sequence-level PI-LMD is obtained by
averaging over all evaluated frames $\mathcal{T}$,
including those for which the previous valid pose
is reused:
\begin{equation}
\mathrm{PI\text{-}LMD}
= \frac{1}{|\mathcal{T}|}
\sum_{t \in \mathcal{T}} \ell_t.
\label{eq:pi_lmd_seq}
\end{equation}
The pseudocode can be found in Algorithm~\ref{alg:pi_lmd}. In practice, we found that the PnP solve can occasionally become numerically unstable, for example when landmarks are nearly coplanar or slightly inconsistent between 2D and 3D, leading to large, spurious changes in the estimated pose. To avoid counting such failures as genuine facial errors, we monitor the mean reprojection error of the PnP solution and introduce a threshold $\tau$ (set to $15$ pixels in our experiments). If the PnP solver fails or the current frame's reprojection error exceeds $\tau$, we discard the newly estimated pose and reuse the last valid pose $(\mathbf R_{t-1}, \mathbf t_{t-1})$ instead. This simple temporal regularization makes PI-LMD robust to occasional PnP failures while leaving the definition in Eq.~\eqref{eq:pi_lmd_frame}--\eqref{eq:pi_lmd_seq} unchanged.
\begin{algorithm}[t]
\caption{Pose-Invariant Landmark Distance (PI-LMD with pose reuse)}
\label{alg:pi_lmd}
\begin{algorithmic}[1]
\STATE \textbf{Input:} 3D landmarks $\{X_t \in \mathbb{R}^{N \times 3}\}_{t=1}^T$
\STATE \hspace{1.9em} 2D landmarks $\{d_t \in \mathbb{R}^{M_t \times 2}\}_{t=1}^T$
\STATE \hspace{1.9em} Camera intrinsics $K \in \mathbb{R}^{3 \times 3}$, threshold $\tau$
\STATE \textbf{Output:} $\text{PI-LMD}$ (pixels)
\STATE
\STATE Initialize distance set $\mathcal{D} \leftarrow \emptyset$
\STATE prev\_has\_pose $\leftarrow$ \textbf{false}
\STATE $(R_{\text{prev}}, t_{\text{prev}})$ undefined
\FOR{$t = 1$ to $T$}
    \STATE $X \leftarrow X_t \in \mathbb{R}^{N \times 3}$, \quad $d \leftarrow d_t \in \mathbb{R}^{M_t \times 2}$
    \STATE $m \leftarrow \min(N, M_t)$
    \STATE $X^{(m)} \leftarrow X[1{:}m,:]$, \quad $d^{(m)} \leftarrow d[1{:}m,:]$
    \IF{prev\_has\_pose}
        \STATE $(\hat{R}, \hat{t}, \text{ok}) \leftarrow \text{solvePnP}(X^{(m)}, d^{(m)}, K,$ init$=(R_{\text{prev}}, t_{\text{prev}}))$
    \ELSE
        \STATE $(\hat{R}, \hat{t}, \text{ok}) \leftarrow \text{solvePnP}(X^{(m)}, d^{(m)}, K)$
    \ENDIF
    \IF{\text{ok}}
        \STATE $\hat{d}_i \leftarrow \pi\!\bigl(K(\hat{R} X^{(m)}_i + \hat{t})\bigr)$ for $i=1,\dots,m$
        \STATE $e_t \leftarrow \frac{1}{m}\sum_{i=1}^m \|\hat{d}_i - d^{(m)}_i\|_2$ \hfill (mean reprojection error)
        \IF{$e_t \le \tau$ \textbf{ or } prev\_has\_pose = \textbf{false}}
            \STATE $(R_t, t_t) \leftarrow (\hat{R}, \hat{t})$
            \STATE prev\_has\_pose $\leftarrow$ \textbf{true}
            \STATE $(R_{\text{prev}}, t_{\text{prev}}) \leftarrow (R_t, t_t)$
        \ELSE
            \STATE $(R_t, t_t) \leftarrow (R_{\text{prev}}, t_{\text{prev}})$ \hfill (reuse previous pose)
        \ENDIF
    \ELSE
        \IF{prev\_has\_pose}
            \STATE $(R_t, t_t) \leftarrow (R_{\text{prev}}, t_{\text{prev}})$ \hfill (reuse previous pose)
        \ELSE
            \STATE \textbf{continue} \hfill (no valid pose yet for this frame)
        \ENDIF
    \ENDIF
    \STATE $\tilde{d}_i \leftarrow \pi\!\bigl(K(R_t X^{(m)}_i + t_t)\bigr)$ for $i=1,\dots,m$
    \STATE $\delta_i \leftarrow \|\tilde{d}_i - d^{(m)}_i\|_2$ for $i=1,\dots,m$
    \STATE Append $\{\delta_i\}_{i=1}^m$ to $\mathcal{D}$
\ENDFOR
\IF{$\mathcal{D}$ is empty}
    \STATE \textbf{return} error
\ENDIF
\STATE $\displaystyle \text{PI-LMD} \leftarrow \frac{1}{|\mathcal{D}|} \sum_{\delta \in \mathcal{D}} \delta$
\STATE \textbf{return} PI-LMD
\end{algorithmic}
\end{algorithm}

Although DYNAMITE directly provides reference 3D facial landmarks, PI-LMD is not specific to DYNAMITE. For datasets that provide a 3D facial mesh, corresponding facial landmarks can be extracted from the mesh. Otherwise, reference 3D facial landmarks can be estimated using an off-the-shelf 3D face fitting method, analogous to the use of detected 2D landmarks in conventional LMD.

\subsection{Synthetic Pose-invariant Sanity Check}
\begin{figure*}[t]
    \centering
    \includegraphics[width=0.95\linewidth]{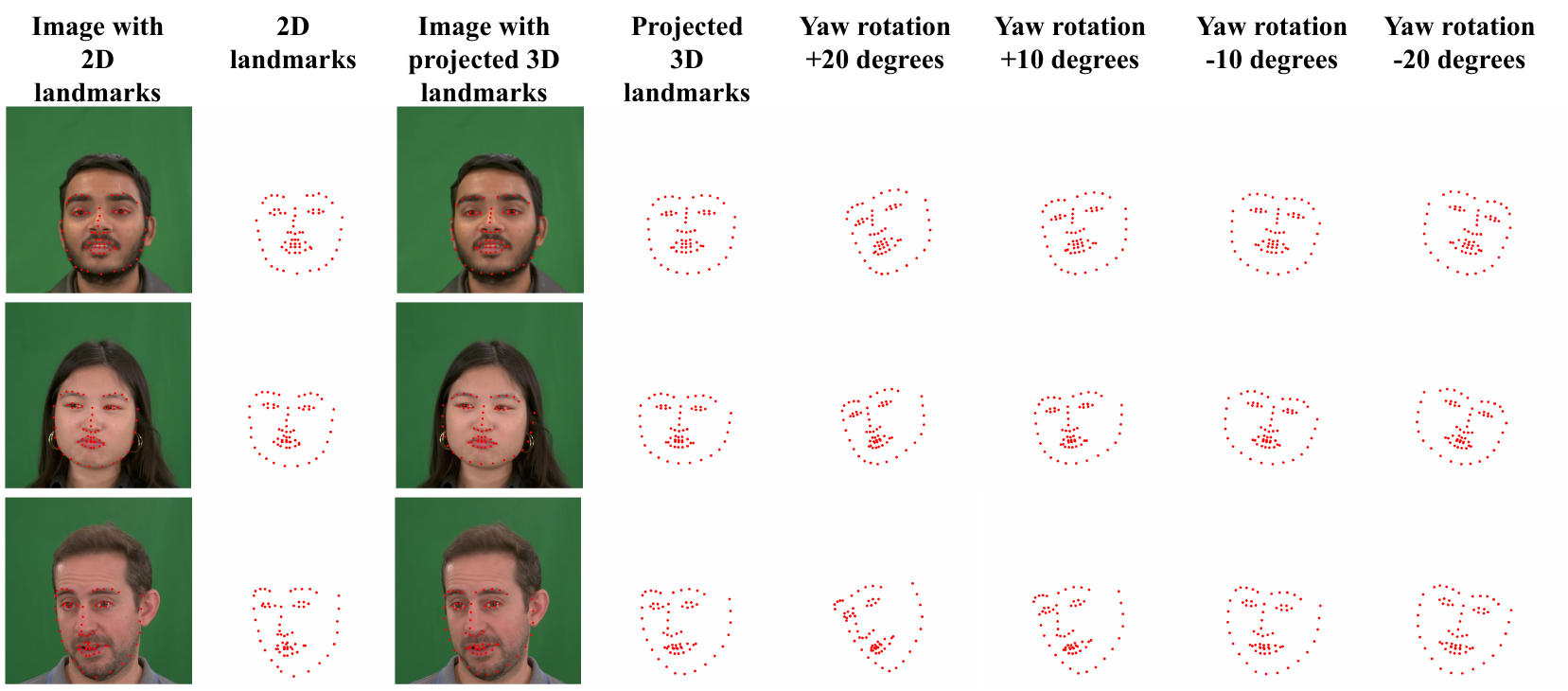}
    \caption{Synthetic examples used for pose-invariance sanity check. Identifiable human images are excluded from the CC BY 4.0 licence.}
    \label{fig:rotation}
\end{figure*}

In Experiment section of the main paper, we validate that PI-LMD is robust to rigid head pose changes, unlike standard LMD. Fig.~\ref{fig:rotation} illustrates synthetic examples used for this sanity check: ground-truth 3D landmarks are rotated by known yaw/pitch offsets and projected to 2D to simulate plausible pose variations.

\subsection{Synthetic Noise Sanity Checks}
\begin{figure}[t]
    \centering
    \includegraphics[width=0.75\linewidth]{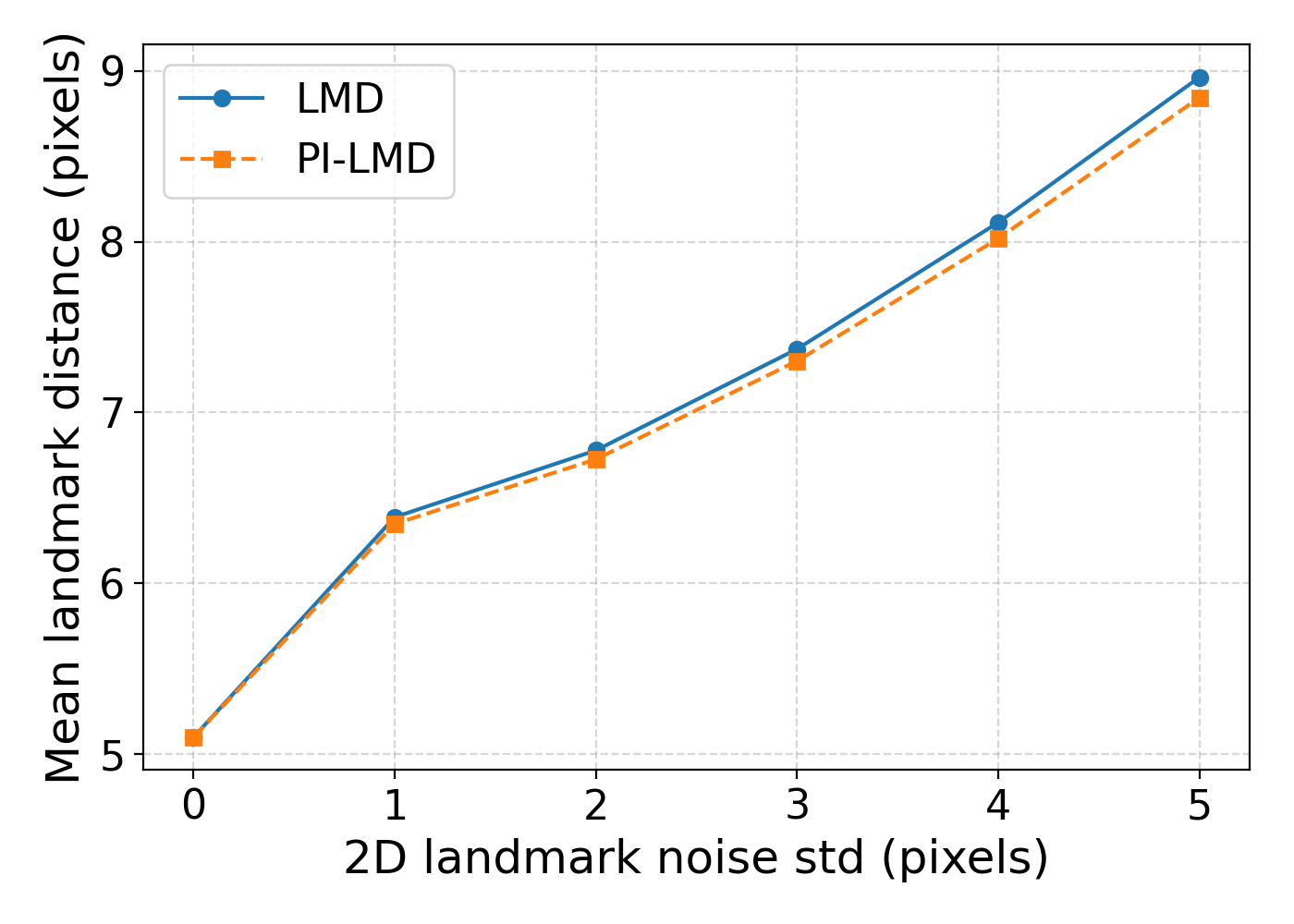}
    \caption{Synthetic noise sanity check: both PI-LMD and LMD are sensitive to 2D landmark detection noise.}
    \label{fig:noise_sensitivity}
\end{figure}

We perform a synthetic sanity check to study the sensitivity of PI-LMD and LMD to 2D facial landmark detection noise. Gaussian noise with standard deviation $\sigma$ pixels is added to 2D landmark detections, and both LMD and PI-LMD are recomputed. As shown in Fig.~\ref{fig:noise_sensitivity}, both metrics increase with $\sigma$, confirming that PI-LMD is not invariant to detection noise—it only factors out rigid pose, not landmark-level perturbations.

\section{Human Study Details}
\textbf{Interface.} We used the HEMVIP interface~\cite{jonell_2021_hemvip}, which adapts MUSHRA-style parallel evaluation to video, i.e., multiple comparable videos presented on the same page so raters can make granular judgments efficiently. The session begins with an instruction page and asks raters to imagine an AI-generated talking face with performance identical to what they see. The rating process continues page by page using the Next and Previous buttons.

\noindent\textbf{Participants.} We recruited 30 raters. Each of them evaluated two matched identity pairs (one female, one male) and completed both the rating and forced-choice tasks. Recruitment considered demographic diversity, although only age ranges and gender were collected from the human study raters. All participants provided informed consent and were informed of the limitations on data withdrawal after distribution.

\noindent\textbf{Procedure.} For either identity, raters completed five rating pages (Likert 0-4) covering: overall performance, lip synchronization, eye movement/gaze, facial expression and head pose/head-neck movement. After all rating pages, the final page collected forced choices for both identities and demographic information (age range and gender).

\noindent\textbf{Stimuli.} Either identity had two clips recorded in different interaction settings: face-to-face conversation and reading scripts from a screen. For fair comparison, we recorded the stimuli under the same conditions ourselves.

\noindent\textbf{Measures.}
\begin{itemize}
    \item \textbf{Rating scale:} 0-4 (“0: strongly not preferred” … “4: strongly preferred”) with aspect specific prompts shown above the two videos. For example, “Regarding the eye movement and gaze … on a scale from 0 to 4, how much would you prefer talking to this face?”
    \item \textbf{Forced choice:} for both identities, the raters selected which of the two clips they prefer to talk to.
\end{itemize}

\subsection{Full analyses}
\textbf{Aspect ratings.} For each rater and each aspect, we computed a within-pair difference
\begin{equation}
    d=C1\_score - C2\_score,
\end{equation}
where C1 = Conversation and C2 = Reading. If the rater saw both identities (female and male), we averaged the two $d$s to get one value per rater per aspect. Positive values mean Face-to-Face Conversation was rated higher. For each aspect we show the median of the per-rater differences with a two-sided 95\% bootstrap CI (B=10,000). To test whether Conversation tends to be higher, we ran a Wilcoxon signed-rank test (one-sided, "greater") on the per-rater differences.
\begin{figure}[h]
  \centering
  \includegraphics[width=0.75\linewidth]{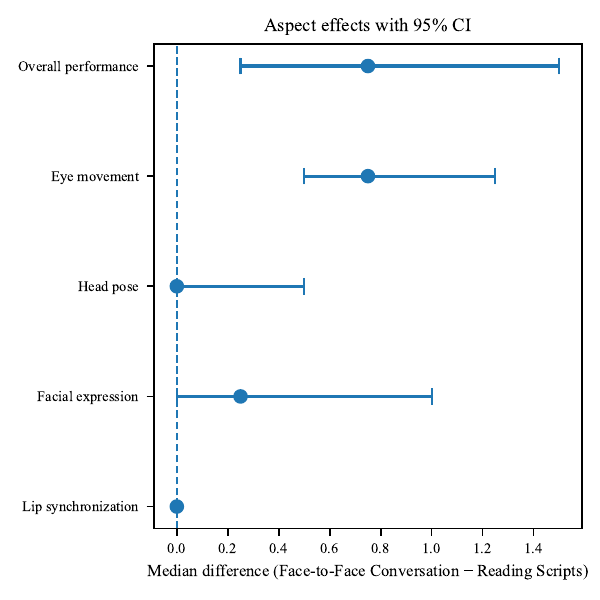}
  \caption{Aspect effects. Median within-rater differences \emph{(Face-to-Face Conversation $-$ Reading Scripts)} with two-sided 95\% bootstrap CIs for overall performance, eye movement, head pose, facial expression, and lip synchronization. Positive values favor conversation.}
  \label{fig:appendix-forest}
\end{figure}

As shown in Fig. \ref{fig:appendix-forest}, face-to-face conversation is clearly higher on overall performance and eye movement. Head pose and facial expression show positive medians but their CIs touch 0 (not conclusive at this sample size). Lip synchronization is ~0 (as expected, since lip synchronization does not differ by design). 

\noindent\textbf{Mechanism analysis.} To investigate whether objective improvements in specific aspects predicted subject preference, we employed a multivariate logistic regression model. For each rater and video pair, the predictors were standardized (z-scored) difference scores \emph{(Face-to-Face Conversation $-$ Reading Scripts)} for four aspects: eye movement, head pose, facial expression, and lip synchronization. The outcome variable was a binary choice ($y = 1$ if the rater chose the conversation clip;$y = 0$ otherwise). We fitted a penalized logistic regression model with L2 regularization. To account for the non-independence of observations within raters and to obtain robust uncertainty estimates, we computed 95\% CI using a cluster bootstrap procedure (B=5,000), resampling raters as the clustering unit. Model coefficients are reported as odds ratios (OR), interpreted as the multiplicative change in the odds of choosing the conversation clip.

\begin{table}[hbt]
  \centering
  \small
  \caption{Mechanism analysis. Logistic models relate per-pair aspect advantages \emph{(Face-to-Face Conversation $-$ Reading Scripts)} to the forced choice. Predictors were standardized. Values are odds ratios (OR) with cluster-bootstrap 95\% CIs (by rater).}
  \begin{tabular}{lc}
    \toprule
    \textbf{Predictor} & \textbf{Multivariate OR [95\% CI]} \\
    \midrule
    Eye movement        & 59.26 \,[10.12, 105.15] \\
    Head pose           &  7.74 \,[ 2.67,  20.66] \\
    Facial expression   & 10.37 \,[ 3.10,  29.28] \\
    Lip synchronization &  0.95 \,[ 0.30,   3.19] \\
    \bottomrule
  \end{tabular}
  
  \label{tab:appendix-mechanism}
\end{table}

As shown in Tab.\ref{tab:appendix-mechanism}, a one-standard-deviation increase in the eye movement difference score was associated with a substantial increase in the odds of selecting the conversation clip. Similarly, significant independent effects were observed for head pose and facial expression. Lip synchronization showed no association, consistent with our expectations and study design.

\clearpage
\section*{Acknowledgments}
We thank all participants for their time and contribution to the data collection. This project is partially supported by NWO (project VI.C.242.088).
\bibliography{aaai2027}


\end{document}